%% file: main.tex
\documentclass[11pt]{article}

\usepackage[preprint]{acl}   
\usepackage{times}
\usepackage{latexsym}
\usepackage[T1]{fontenc}
\usepackage[utf8]{inputenc}
\usepackage{microtype}
\usepackage{inconsolata}
\usepackage{amsmath,amssymb,amsthm}
\usepackage{graphicx}
\usepackage{booktabs}
\usepackage{algorithm}
\usepackage{algpseudocode}
\usepackage{placeins}
\usepackage{cuted}
\usepackage{capt-of}
\usepackage{pgfplots}
\usepgfplotslibrary{groupplots}
\pgfplotsset{compat=1.18}
\graphicspath{{figures/}}
\newcommand{\method}{\textsc{JASCO}}
\newcommand{\E}{\mathbb{E}}
\newcommand{\ind}{\mathbf{1}}
\newcommand{\sigmoid}{\operatorname{sigmoid}}
\newcommand{\clip}{\operatorname{clip}}
\newcommand{\logit}{\operatorname{logit}}
\theoremstyle{plain}
\newtheorem{assumption}{Assumption}
\newtheorem{lemma}{Lemma}
\newtheorem{proposition}{Proposition}
\newtheorem{corollary}{Corollary}
\title{From Confidence to Reliability: Error-Controlled Online LLM Judging with Adaptive JEV Cascades}
\author{
  Yiquan Liu$^{1}$ \quad
  Sheng Chang$^{1}$ \quad
  Weibo Gao$^{2}$ \quad
  Zirui Hu$^{3}$ \quad
  Zheng Zhang$^{3}$ \\
  $^{1}$University of Science and Technology of China \quad
  $^{2}$The Hong Kong Polytechnic University \\
  $^{3}$Nanyang Technological University \\
  \small\texttt{\{liuyiquan, changsheng\}@mail.ustc.edu.cn} \quad
  \texttt{iamweibogao@gmail.com} \quad \texttt{\{zirui.hu, zhengzhang\}@ntu.edu.sg}
} 

\begin{document}

\raggedbottom
\maketitle
\begin{abstract}

Large language models (LLMs) are widely used as judges, yet controlling their error rates in online settings remains challenging. Existing selective judging methods offer statistical error guarantees but typically require pre-deployment calibration data, which may be unavailable in online scenarios, whereas JEV-based cascading leverages informative native confidence scores to reduce reliance on such data but lacks explicit error control.
To address this gap, we propose \method{} (Judging with Adaptive Selective Cascades Online), a closed-loop framework that integrates online confidence calibration, adaptive cascading under a shared error budget, and selective human feedback. Together, these components enable online error control without requiring pre-deployment calibration data.
Theoretically, we establish a conditional asymptotic error bound for the overall cascade. Empirically, across PPE, RM-Bench, and RewardBench~2, \method{} achieves error rates below the 5\% target with 83.5\%--94.2\% coverage, yielding lower error rates than fixed-threshold cascading while offering competitive error--coverage trade-offs compared with offline-calibrated baselines.
\end{abstract}
\input{introduction}
\input{method}

\input{theory}
\input{experiments}
\FloatBarrier
\input{discussion}
\bibliography{references}
\clearpage
\appendix
\input{appendix}
\end{document}

%% file: introduction.tex
\section{Introduction}
\label{sec:intro}


Large language models (LLMs) are increasingly used as judges,
offering a scalable alternative to costly human evaluation
\citep{zheng2023judging,liu2023geval}.
Their use is expanding from offline benchmarking to online
evaluation \citep{huo2024real,lu2026feedback}, where
evaluation items arrive sequentially and require timely
decisions. However, even capable LLM judges can produce
incorrect judgments with high confidence
\citep{xiong2024uncertainty}.
As these judgments may directly inform downstream decisions,
controlling judging errors is essential for reliable online
evaluation \citep{jung2025trust,gibbs2026auditing}. Specifically, the error rate among automatically
accepted judgments should not exceed a user-specified
tolerance.

\input{intro_figure}

Selective judging addresses this objective by accepting reliable judgments and abstaining on uncertain ones \citep{geifman2017selective}. Existing approaches with statistical error guarantees typically rely on human-labeled calibration data collected before deployment \citep{jung2025trust,badshah2026scope,badshah2026retrieve}. Yet such pre-deployment calibration data are often unavailable in advance. When human labels are acquired only during deployment, the system faces a \textbf{cold-start dilemma}: it must begin judging immediately, before enough labels have accumulated to calibrate its error estimates. This motivates our central question:

\emph{How can we control the error rate of online LLM judging without pre-deployment calibration data, using only deployment-time human feedback?}

JEV, a lightweight decision model that directly outputs verdict probabilities
\citep{rao2026rubric}, offers a promising starting point for addressing this
question. Its informative native confidence provides a useful initial signal
of judgment correctness before human feedback becomes available. While JEV
alone has limited accuracy on difficult tasks, cascading it with a stronger
judge can maintain judging accuracy at lower inference cost
\citep{li2026jev}. However, this cascade uses confidence primarily for
cost-saving escalation rather than explicit control of the error rate among
reported verdicts.

Turning a JEV cascade into an error-controlled online judge involves three coupled obstacles. First, although native confidence gives a useful starting signal, raw scores from both judges can still be miscalibrated \citep{guo2017calibration,xiong2024uncertainty}. Second, because accepted verdicts from both stages jointly determine the overall error rate, acceptance, escalation, and abstention must be coordinated under a shared error budget. Third, without pre-deployment calibration data, the system must acquire informative human feedback online---too little is insufficient for reliable calibration, while too much incurs high annotation cost.


To address these challenges, we propose \method{} (Judging with Adaptive Selective Cascades Online), an online selective judging framework built upon JEV-based cascading (Figure~\ref{fig:introcomparison}).  First, to mitigate the miscalibration of native confidence scores, we introduce \textbf{online confidence calibration}, which estimates each judge's correctness probability and progressively refines it as human feedback arrives. Second, to coordinate risk across the two judging stages, we design \textbf{adaptive two-threshold cascading}, which dynamically adjusts acceptance and escalation decisions to satisfy a shared estimated error budget. Third, to enable continuous adaptation with limited annotation effort, we develop a \textbf{selective gold-label acquisition} strategy that obtains human labels through abstentions and random audits of stronger-judge acceptances. Together, these components form a closed-loop system that starts from native confidence and adapts using only deployment-time feedback to control the error rate.

Theoretically, we establish a conditional asymptotic error bound showing that the overall cascade error rate approaches the target tolerance up to any remaining underestimation of judging risk. Empirically, across PPE, RM-Bench, and RewardBench~2, \method{} keeps error rates below the 5\% target with automated coverage ranging from 83.5\% to 94.2\%. Compared with existing cascading and selective judging approaches, \method{} achieves competitive error--coverage trade-offs while reducing reliance on stronger judges in several settings.

Our main contributions are threefold:
\vspace{-0.2em}
\begin{itemize}
    \item \textbf{Problem.} We study error-controlled online LLM judging using only deployment-time feedback, leveraging JEV-based cascading as a practical starting point.
    \item \textbf{Method.} We propose \method{}, a closed-loop online framework integrating online confidence calibration, adaptive two-threshold cascading, and selective gold-label acquisition.
    \item \textbf{Theory and experiments.} We derive a conditional asymptotic error bound for the overall cascade and validate \method{} across three benchmarks.\footnote{Code is available at \url{https://github.com/Liuyiquan461/JASCO}.}
\end{itemize}

\section{Related Work}
\label{sec:related}
\paragraph{LLMs as Judges.}
As LLMs expand across diverse applications \citep{li2025unirag,li2024optimizing,gao2025agent4edu,zhan2025coderagent}, LLM judges provide scalable evaluation \citep{zheng2023judging,liu2023geval} but face cost and calibration challenges. JEV instead outputs verdict probabilities directly: \citet{li2026jev} use its native confidence for cost-saving escalation with pre-deployment thresholds, and \citet{rao2026rubric} highlight decision-model efficiency alongside correlated cascade errors. However, JEV-based cascading lacks explicit error control.

\paragraph{Selective judging and online feedback.}
Selective prediction trades coverage for lower error \citep{geifman2017selective}. Cascaded Selective Evaluation (CSE) \citep{jung2025trust} and SCOPE \citep{badshah2026scope} set acceptance thresholds via binomial tests or preference entropy, but both require offline calibration before deployment. With online feedback, earlier decisions can improve selection power \citep{lu2026feedback}, and additive thresholding (AT) updates a single judge's threshold online from audits \citep{gibbs2026auditing}.

\paragraph{Confidence calibration and risk control.}
Probability calibration aligns confidence with observed correctness \citep{guo2017calibration}. Conformal risk control bounds expected monotone loss, while Learn then Test selects risk-controlled rules via multiple testing on calibration data \citep{angelopoulos2024crc,angelopoulos2025ltt}. Related trustworthy-AI work studies controlled detection \citep{hu2025statistical}, conformal factuality under shift \citep{hu2026cofact}, and fairness \citep{liu2023fairlisa,zhang2026other}. For online selection, \citet{huo2024real} estimate local error probabilities from offline data to control false selection rates, and \citet{huoscs} study online selection with false acceptance control for LLM safety.

%% file: intro_figure.tex

\begin{figure}[t]
 \centering
 \includegraphics[width=\columnwidth]{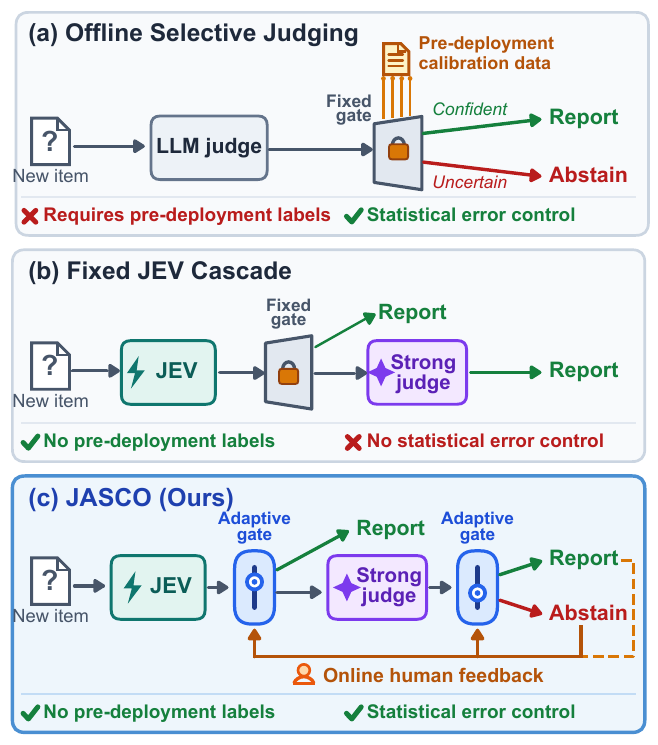}
\caption{\textbf{Comparison of LLM judging paradigms.} Offline selective judging provides error control guarantees but requires pre-deployment calibration data. Fixed JEV cascading with a prespecified gate requires no pre-deployment calibration data but lacks an error control guarantee. JASCO bridges this gap by adapting its gates using online human feedback alone.}
 \vspace{-5pt}
 \label{fig:introcomparison}
\end{figure}

%% file: method.tex
\begin{figure*}[t]
 \centering
 \includegraphics[width=\textwidth]{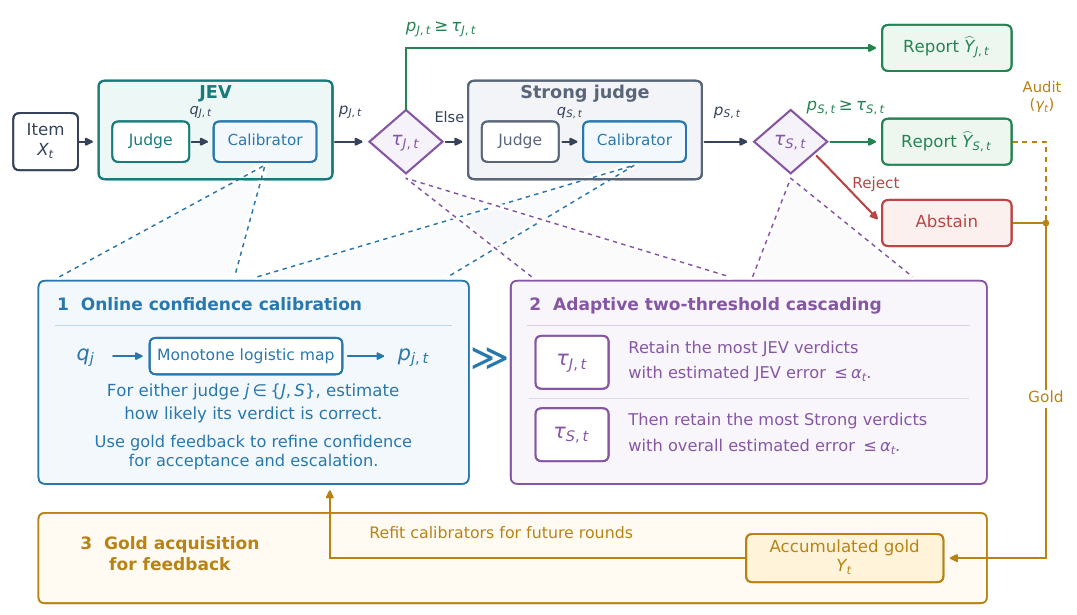}
 \caption{Overview of \method{}.}
 \label{fig:cascadeflow}
 \vspace{-10pt}
\end{figure*}

\section{Preliminaries}
\label{sec:prelim}
Each item $X=(Q,a_1,a_2)$ consists of an instruction $Q$ and two candidate responses $a_1,a_2$. The gold label $Y\in\{1,2\}$ identifies the correct response. Each judge $j\in\{J,S\}$ returns a verdict $\widehat Y_j\in\{1,2\}$ and a confidence score $q_j\in[0.5,1]$ indicating how likely that verdict is to be correct. We first query the inexpensive judge $J$ (JEV). If its verdict is sufficiently trustworthy, we report it; otherwise, we query the stronger judge $S$ and again decide whether to accept its verdict. If neither verdict is accepted, the system abstains and requests a gold label to resolve the item. Human-resolved abstentions do not count as AI outputs.

Items in the stream $\mathcal D=(X_i)_{i\ge1}$ arrive one at a time, starting without gold labels. Define the report indicator $A_i=\ind\{X_i\text{ is reported}\}$. For a reported verdict $\widehat Y_i$, let $L_i=\ind\{Y_i\neq\widehat Y_i\}$ indicate an error. Our goal is to maximize expected coverage $C_t$ while keeping the error rate $\mathcal R_t$ among reported verdicts within a tolerance $\alpha\in(0,1)$:

\vspace{-5pt}
\begin{align*}
&\max\;C_t:=\dfrac{\E\!\left[\sum_{i=1}^t A_i\right]}{t}\\
 &\text{s.t.}\;\mathcal R_t:=\frac{\E\!\left[\sum_{i=1}^t L_iA_i\right]}
 {\E\!\left[\sum_{i=1}^t A_i\right]}\le\alpha.
\end{align*}
\vspace{-5pt}
\section{Method}
\label{sec:method}

To control the error rate of online judging without pre-deployment calibration data, we design three interconnected components in \method{} (Figure~\ref{fig:cascadeflow}). First, \emph{online confidence calibration} converts each judge's native confidence into an estimated correctness probability, providing the basis for risk estimation. Second, based on these estimates, \emph{adaptive two-threshold cascading} determines whether to accept JEV, escalate to the stronger judge, or abstain under a shared estimated error budget. Third, guided by these decisions, \emph{selective gold-label acquisition} collects human feedback to refine the calibrators and consequently update the cascade thresholds. Next, we describe each component in detail.

\subsection{Online Confidence Calibration}
\label{method::calibration}
Native confidence can overestimate or underestimate the probability of correctness, making the same numerical threshold behave differently across judges and workloads \citep{guo2017calibration,xiong2024uncertainty}. Confidence calibration addresses this mismatch by learning how scores relate to observed correctness. For each judge $j\in\{J,S\}$, we fit a monotone logistic map of the log-odds \citep{kull2017beta} using gold labels acquired before round $t$:
\[ 
p_{j,t}(q)=\sigmoid \ \!\bigl(a_{j,t}\logit(q)+b_{j,t}\bigr),
 \quad a_{j,t}\ge0.
\]
The map estimates the probability that a verdict with native confidence $q$ is correct. Monotonicity preserves the ordering of confidence scores while adjusting their probability values. Both maps start at the identity, $(a_{j,1},b_{j,1})=(1,0)$, so the system can make decisions immediately using native confidence at the start of the stream. As gold labels accumulate, the maps adapt to the observed relationship between confidence and correctness. Fitting and regularization details appear in Appendix~\ref{app:calibration}.

\subsection{Adaptive Two-Threshold Cascading}
The two thresholds use these calibrated probabilities to govern different choices. Before calling the stronger judge, the first threshold $\tau_{J,t}$ determines whether to accept JEV's verdict to avoid an unnecessary call. After escalation, the call has already been made, and the second threshold $\tau_{S,t}$ determines whether to report the stronger verdict or abstain to control error. For item $X_t$, we abbreviate each queried judge's calibrated confidence $p_{j,t}(q_{j,t})$ as $p_{j,t}$. The decision rule is
\vspace{-5pt}
\[
    \widehat Y_t =
    \begin{cases}
  \widehat Y_{J,t}, & p_{J,t}\ge\tau_{J,t},\\
      \widehat Y_{S,t}, & p_{J,t}<\tau_{J,t},\ p_{S,t}\ge\tau_{S,t},\\
      \mathrm{abstain}, & \text{otherwise}.
 \end{cases} 
\]
\paragraph{Risk estimation for candidate thresholds.}
Let $\mathcal H_{j,t}$ index the historical items whose observed scores are used to select judge $j$'s current threshold, including the current call. JEV uses all arrivals; Strong uses the subset of past actual calls that would still be escalated under the current JEV gate. We estimate the risk of a historical verdict as
\[ 
\widehat r_{j,t}(q_{j,t'})
 =\max\{1-q_{j,t'},1-p_{j,t}(q_{j,t'})\}.
\]
Here $q_{j,t'}$ is judge $j$'s native confidence on item $X_{t'}$, while $p_{j,t}$ is the current calibration map. The maximum retains the native-risk floor while allowing calibrated risk to increase the estimate when feedback indicates lower correctness. If either source is conservative about correctness, the resulting risk estimate is conservative too. For a candidate threshold $u$ on the grid $\mathcal G=\{0.00,0.01,\ldots,1.00\}$, we count the verdicts that would pass and sum their estimated risks:
\begin{align*}
 \mathcal A_{j,t}(u)&=\{t'\in\mathcal H_{j,t}:p_{j,t}(q_{j,t'})\ge u\},\\
N_{j,t}(u)&=|\mathcal A_{j,t}(u)|,\\
 \widehat E_{j,t}(u)&=\sum_{t'\in\mathcal A_{j,t}(u)}\widehat r_{j,t}(q_{j,t'}).
\end{align*}
The set $\mathcal A_{j,t}(u)$ lists candidate acceptances; $N_{j,t}(u)$ and $\widehat E_{j,t}(u)$ are their count and estimated errors.

\paragraph{JEV threshold.}
Early in the stream, historical candidate sets are small and calibrators are still adapting, so plug-in risk estimates suffer from finite-sample estimation variance. To buffer this early uncertainty without sacrificing asymptotic efficiency, we reserve a vanishing risk margin $\delta_t\in[0,\alpha]$ ($\delta_t\to0$) and use the conservative search budget $\alpha_t=\alpha-\delta_t$ for both stages. This makes early decisions more conservative while allowing the budget to approach the nominal target $\alpha$ as observations accumulate. For JEV, $\mathcal H_{J,t}=\{1,\ldots,t\}$. After observing its current score, we choose the threshold that retains the most JEV verdicts with average estimated risk at most $\alpha_t$:\begin{equation}
\begin{gathered}
 \tau_{J,t}\in\arg\max_{u\in\mathcal G}\;N_{J,t}(u)\quad \text{s.t.}\;\frac{\widehat E_{J,t}(u)}{N_{J,t}(u)}\le\alpha_t.
\end{gathered}
 \label{eq:jgate}
\end{equation}

Retaining reliable JEV verdicts avoids unnecessary calls to the stronger judge, reducing cost within the estimated error tolerance.

\paragraph{Stronger threshold.}
If JEV's verdict is not accepted, we query Strong and form
$ \mathcal H_{S,t}=\{t'\le t:\;S\text{ was queried on }X_{t'},\quad
 p_{J,t}(q_{J,t'})<\tau_{J,t}\}.
$ This makes the two stages' candidate sets disjoint. With $\tau_{J,t}$ fixed, we select
\begin{equation}
\begin{gathered}
 \tau_{S,t}\in\arg\max_{s\in\mathcal G\cup\{+\infty\}}\;N_{S,t}(s)\\
 \text{s.t.}\quad\frac{\widehat E_{J,t}(\tau_{J,t})+\widehat E_{S,t}(s)}{N_{J,t}(\tau_{J,t})+N_{S,t}(s)}\le\alpha_t.
\end{gathered}
 \label{eq:jointgate}
\end{equation}
Here $s=+\infty$ means accepting no Strong verdicts. This retains as many Strong verdicts as possible within the combined estimated-risk budget.

\subsection{Selective Gold-Label Acquisition}
When the cascade abstains, neither judge's verdict is accepted. We therefore request a gold label to resolve the item and learn from the result. However, relying only on abstention labels concentrates feedback on low-confidence items, leaving errors among accepted verdicts underrepresented and weakening calibration in the acceptance region \citep{beygelzimer2009importance,gibbs2026auditing}. Selective auditing addresses this gap by adding feedback from accepted verdicts \citep{gibbs2026auditing}. We therefore audit a small random fraction of stronger-stage acceptances. Both judges have been queried on these escalated items, so one gold label provides correctness feedback for both calibrators. Focusing audits on this subset also reduces reviews compared with sampling all accepted outputs at the same rate.

Let $G_t$ indicate whether we request gold for $X_t$. We draw $G_t\sim\operatorname{Bernoulli}(\pi_t^{\mathrm{gold}})$, where
\[
 \pi_t^{\mathrm{gold}}=
 \begin{cases}
  1, & \text{abstention},\\
  \gamma_t, & \text{stronger-stage acceptance},\\
  0, & \text{otherwise}.
 \end{cases}
\]
The audit rate $\gamma_t\in[0,1]$ controls the human review effort and can be adjusted over time to suit the user's feedback budget.

Gold is revealed after the current verdict and acceptance decision. Each new label indicates whether each queried judge was correct and is used to update its calibrator. Future thresholds are then selected using the refined probabilities and risk estimates. Algorithm~\ref{alg:cascade} summarizes the full procedure.

%% file: theory.tex
\section{Theoretical Analysis}
\label{sec:theory}
We relate online decisions to a limiting cascade under assumptions on stream stability, calibration convergence, threshold feasibility, and risk underestimation, yielding a conditional asymptotic error bound.

\begin{assumption}[Stable stream and calibration maps]
\label{ass:stable-stream}
Items, gold labels, and both judges' potential scores and verdicts are jointly i.i.d.\ across rounds. For each judge $j\in\{J,S\}$, the map $p_{j,t}$ converges uniformly almost surely to a deterministic map $p_j^\star$.
\end{assumption}

With $0\le\delta_t\le\alpha$ and $\delta_t\to0$, the \emph{limiting cascade} runs the population searches at budget $\alpha$ under $p_J^\star,p_S^\star$ (with thresholds $\tau_J^\star,\tau_S^\star$, where Strong is restricted to items escalated by $\tau_J^\star$). Let $D_i,D_i^\star\in\{J,S,\mathrm{abstain}\}$ denote the online and limiting decisions on $X_i$.

\begin{assumption}[Grid regularity and feasibility]
\label{ass:grid-regularity}
For each judge $j$, $\Pr(p_j^\star(q_j)=v)=0$ for all $v\in\mathcal G$. At least one JEV cutoff $u\in\mathcal G$ has positive coverage and population estimated risk below $\alpha$, and no positive-coverage JEV cutoff $u$ or Strong cutoff $s\in\mathcal G\cup\{+\infty\}$ (given $\tau_J^\star$) has population estimated risk equal to $\alpha$.
\end{assumption}

Together, Assumptions~\ref{ass:stable-stream} and~\ref{ass:grid-regularity} ensure positive limiting coverage and stable threshold selection as $\alpha_t\to\alpha$ (see Appendix~\ref{app:feedback-consistency} for consistency conditions under selective feedback; \citealp{chen1999strong,denis2020consistency}).

Let $A_j^\star$ be the event that the limiting cascade reports judge $j$'s verdict, and let $m_j(q)$ be its true correctness probability given score $q$ (on the full stream for JEV, and conditional on limiting escalation for Strong; Appendix~\ref{app:asymptotic-definitions}).

\begin{assumption}[Risk underestimation on limiting reports]
\label{ass:limiting-calibration}
For each judge with $\Pr(A_j^\star)>0$, some $\varepsilon_j\in[0,1]$ satisfies
\[
 \min\{q_j,p_j^\star(q_j)\}-m_j(q_j)\le\varepsilon_j
 \quad\text{a.s. on }A_j^\star.
\]
Set $\varepsilon_j=0$ when $\Pr(A_j^\star)=0$.
\end{assumption}

Assumption~\ref{ass:limiting-calibration} bounds how much the limiting risk estimate $r_j^\star(q):=\max\{1-q,1-p_j^\star(q)\}=1-\min\{q,p_j^\star(q)\}$ can underestimate true error; $\varepsilon_j=0$ whenever either native or calibrated confidence is conservative on $A_j^\star$ \citep{guo2017calibration}.

\begin{proposition}[Asymptotic error control with risk underestimation]
\label{prop:asymptotic-risk}
Under Assumptions~\ref{ass:stable-stream}--\ref{ass:limiting-calibration} and $\delta_t\to0$, let $w_j=\Pr(A_j^\star)$, $c_\star=w_J+w_S$, $\mathcal R_\star$ be the limiting error rate among reports, and $\zeta_t=\frac{1}{t}\sum_{i=1}^t\Pr(D_i\ne D_i^\star)$ be the expected decision disagreement rate between the online and limiting cascades. Set $\bar\varepsilon=(w_J\varepsilon_J+w_S\varepsilon_S)/c_\star$. Then $c_\star>0$, $\zeta_t\to0$, and for all $t$ with $\zeta_t<c_\star$,
\begin{equation}
  \mathcal R_t \le \alpha + \bar\varepsilon + \frac{\zeta_t}{c_\star - \zeta_t} = \alpha + \bar\varepsilon + o(1).
 \label{eq:asymptotic-remainder}
\end{equation}
Consequently, $\lim_{t\to\infty}\mathcal R_t = \mathcal R_\star \le \alpha + \bar\varepsilon$, and $\lim_{t\to\infty}\mathcal R_t \le \alpha$ when $\bar\varepsilon=0$.
\end{proposition}

Here $\zeta_t/(c_\star-\zeta_t)$ vanishes as online decisions stabilize, while $\bar\varepsilon$ is the report-weighted risk underestimation (zero when estimates are conservative). Appendix~\ref{app:asymptotic-proof} gives the proof and a signed-average extension (Corollary~\ref{cor:mean-risk-gap}).

%% file: experiments.tex
\newcommand{\goldparts}[3]{\makebox[2.35em][c]{#1}\,{+}\,\makebox[3.15em][c]{#2}\,{=}\,\makebox[2.35em][c]{#3}}
\section{Experiments}
\label{sec:experiments}
We conduct experiments to investigate the effectiveness
of JASCO in error-controlled online LLM judging, its
online adaptability, and the roles of its key components.
Specifically, we aim to answer the following research
questions:

\begin{itemize}
    \setlength{\topsep}{3pt}
    \setlength{\itemsep}{1pt}
    \setlength{\parsep}{0pt}
    \item \textbf{RQ1 (Overall Effectiveness):} Can \method{} control judging errors without offline calibration data while maintaining high automated coverage and resource efficiency?
    \item \textbf{RQ2 (Online Adaptability):} Can \method{} adapt online to non-stationary domain-block streams where offline-calibrated gates drift?
    \item \textbf{RQ3 (Confidence Reliability):} How do native confidence quality and online calibration affect error control?
    \item \textbf{RQ4 (Adaptive Cascading):} How does adapting both decision thresholds contribute to reliable and efficient cascading?
    \item \textbf{RQ5 (Feedback Efficiency):} How do the amount and scope of audit feedback affect judging reliability and resource consumption?
\end{itemize}
\subsection{Experimental Setup}
We evaluate on 1,547 PPE Correctness pairs from instruction, knowledge, mathematics, and STEM \citep{frick2025ppe}; 1,097 RM-Bench pairs from chat, mathematics, safety-refuse, and safety-response \citep{liu2025rmbench}; and 1,863 RewardBench~2 prompts spanning six domains \citep{malik2025rewardbench2}. Each item contains an instruction and two candidate responses. We use JEV~1.13.0, and DeepSeek v4.1 Flash is the strong judge. For each pool, we replay 100 random arrival orders, starting each online policy without gold labels.

For JASCO's two adaptive threshold searches, we set $\delta_t=\min\{\alpha,c/\sqrt t\}$ with $c=0.1$, so $\alpha_t=\max\{0,\alpha-c/\sqrt t\}$, where $t\ge 1$ indexes arrivals. We keep $c=0.1$ fixed throughout, except in the margin sweep in Appendix~\ref{sec:marginsweep}. The margin decays to zero; all reported errors are evaluated against the nominal target $\alpha$.

Early in a stream, few labeled examples are available to learn the calibration maps. We therefore allocate more audits early and gradually reduce their frequency as the labeled history grows. Unless otherwise stated, all error targets use the same smooth audit probability
\begin{equation}
 \gamma_t=p_{\min}+(p_{\max}-p_{\min})\exp\!\left[-(k_t/\tau_a)^2\right],
 \label{eq:experimentaudit}
\end{equation}
where $k_t$ counts prior stronger-stage acceptances and $\tau_a$ sets the decay scale. The upper bound $p_{\max}$ is the initial audit probability, and the lower bound $p_{\min}$ keeps spot checks going later in the stream. We set $p_{\min}=5\%$, $p_{\max}=30\%$, and
$
 \tau_a=\frac{50}{(p_{\max}-p_{\min})\sqrt{\pi}/2}.
$

\begin{table*}[t]
\centering
\begingroup
\fontsize{8}{9.5}\selectfont
\setlength{\tabcolsep}{1.5pt}
\renewcommand{\arraystretch}{1.06}
\begin{tabular*}{\textwidth}{@{\extracolsep{\fill}}l*{3}{r}c@{\hspace{8pt}}*{3}{r}c@{}}
\toprule
Method & \multicolumn{4}{c}{PPE} & \multicolumn{4}{c}{RM-Bench} \\
\cmidrule(lr){2-5}\cmidrule(lr){6-9}
 & Error & Coverage & Escalation & Gold & Error & Coverage & Escalation & Gold \\
\cmidrule(lr){5-5}\cmidrule(lr){9-9}
 &  &  &  & \goldparts{Audit}{Abstain}{Total} &  &  &  & \goldparts{Audit}{Abstain}{Total} \\
\midrule
\multicolumn{9}{l}{\textit{Non-selective}} \\
JEV & 21.202 & 100.00 & 0.00 & $\text{-----}\qquad \text{-----}\qquad \text{-----}$ & 13.856 & 100.00 & 0.00 & $\text{-----}\qquad \text{-----}\qquad \text{-----}$ \\
DeepSeek & 6.917 & 100.00 & 100.00 & $\text{-----}\qquad \text{-----}\qquad \text{-----}$ & 4.831 & 100.00 & 100.00 & $\text{-----}\qquad \text{-----}\qquad \text{-----}$ \\
Fixed threshold & 7.175 & 100.00 & 75.05 & $\text{-----}\qquad \text{-----}\qquad \text{-----}$ & 4.831 & 100.00 & 51.23 & $\text{-----}\qquad \text{-----}\qquad \text{-----}$ \\
\midrule
\multicolumn{9}{l}{\textit{Selective}} \\
JEV & 4.689 & 33.66 & 0.00 & \goldparts{4.82}{66.34}{71.15} & 4.154 & 63.43 & 0.00 & \goldparts{7.68}{36.57}{44.25} \\
DeepSeek & 4.731 & 92.49 & 100.00 & \goldparts{7.74}{7.51}{15.25} & 3.948 & 95.69 & 100.00 & \goldparts{9.23}{4.31}{13.54} \\
AT & 5.231 & 64.94 & 100.00 & \goldparts{3.15}{35.06}{38.22} & 3.975 & 88.05 & 100.00 & \goldparts{4.23}{11.95}{16.18} \\
Offline CSE & 2.861 & 84.17 & 87.28 & \textit{17.32 (offline)} & 0.425 & 55.12 & 74.85 & \textit{12.03 (offline)} \\
Offline SCOPE & 4.758 & 93.73 & 100.00 & \textit{17.32 (offline)} & 3.878 & 96.44 & 100.00 & \textit{12.03 (offline)} \\
\midrule
\textbf{JASCO (ours)} & \textbf{4.177} & \textbf{89.35} & \textbf{79.92} & \textbf{\goldparts{6.64}{10.65}{17.29}} & \textbf{4.177} & \textbf{94.20} & \textbf{39.69} & \textbf{\goldparts{6.14}{5.80}{11.94}} \\
\bottomrule
\end{tabular*}
\endgroup
\caption{Main results at $\alpha=5\%$ on PPE and RM-Bench. All metrics are percentages.}
\label{tab:main05}
\vspace{-8pt}
\end{table*}

\paragraph{Baselines.}
\emph{Non-selective} baselines are \textbf{JEV}, \textbf{DeepSeek}, and \textbf{fixed-threshold} cascading \citep{li2026jev}, which accepts JEV when native $q_J\ge1-\alpha$ and otherwise reports DeepSeek. These acquire no gold. \emph{Selective} \textbf{JEV} and \textbf{DeepSeek} each use our monotone logistic calibrator, max risk proxy, and the same decaying search budget $\alpha_t$ ($c=0.1$), learning from abstention gold and smooth acceptance audits. \textbf{AT} \citep{gibbs2026auditing} uses DeepSeek on every item and updates a native-confidence threshold online from audit feedback. \textbf{Offline CSE} \citep{jung2025trust} fits cascade gates using its official implementation; \textbf{Offline SCOPE} \citep{badshah2026scope} selects DeepSeek judgments by bidirectional preference entropy from output probabilities. Both offline methods use the same random calibration prefix, matching JASCO's mean gold budget rounded up, and are evaluated on the remaining items. Appendix~\ref{app:baselines} gives details.

\paragraph{Metrics.}
We report \textbf{Error}, the pooled fraction of incorrect AI outputs; \textbf{Coverage}, the fraction of arriving items with an AI output; \textbf{Escalation}, the fraction sent to the strong judge; \textbf{Gold}, the fraction receiving a gold label. Gold includes both audits and abstentions.

\begin{figure*}[t]
\centering
\includegraphics[width=\textwidth]{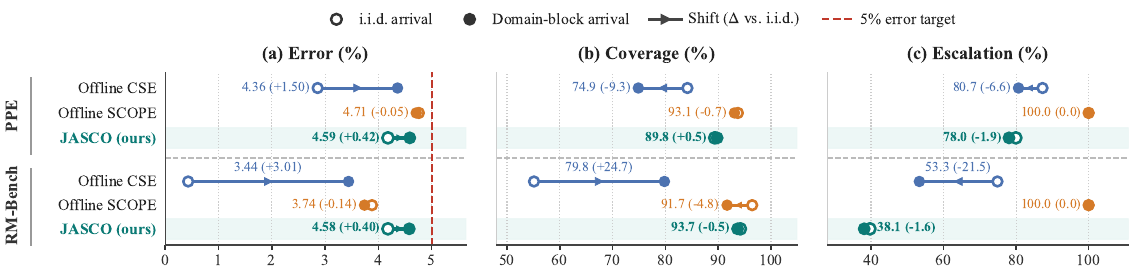}
\vspace{-4pt}
\caption{Domain-block vs.\ i.i.d.\ results at $\alpha=5\%$ over 100 random domain orders (\%). Hollow/filled circles mark i.i.d.\ (Table~\ref{tab:main05}) and domain-block values; labels report domain-block values and shifts $\Delta$.}
\label{fig:domain-shift}
\vspace{-8pt}
\end{figure*}

\subsection{Overall Effectiveness (RQ1)}
\label{sec:alpha05}
We evaluate whether JASCO meets a strict error target while retaining AI outputs and reducing both model calls and gold labels. We use the same $\alpha=5\%$ online configuration across three levels of first-stage difficulty: PPE is the hardest for JEV, RM-Bench is intermediate, and the RewardBench~2 pairwise pool is the easiest.

\begin{table}[t]
\centering
\begingroup
\fontsize{8}{9.5}\selectfont
\setlength{\tabcolsep}{2pt}
\renewcommand{\arraystretch}{1.06}
\begin{tabular*}{\columnwidth}{@{\extracolsep{\fill}}lrrrr@{}}
\toprule
Method & Error & Coverage & Escalation & Gold \\
\midrule
\multicolumn{5}{l}{\textit{Non-selective}} \\
JEV & 9.608 & 100.00 & 0.00 & $\text{-----}$ \\
DeepSeek & 7.515 & 100.00 & 100.00 &  $\text{-----}$ \\
Fixed threshold & 7.193 & 100.00 & 48.90 &  $\text{-----}$ \\
\midrule
\multicolumn{5}{l}{\textit{Selective}} \\
JEV & 2.070 & 72.88 & 0.00 & 33.38 \\
DeepSeek & 2.122 & 81.18 & 100.00 & 25.52 \\
AT & 4.146 & 69.53 & 100.00 & 33.85 \\
Offline CSE & 3.705 & 87.82 & 21.03 & \textit{19.16 (offline)} \\
Offline SCOPE & 4.697 & 92.58 & 100.00 & \textit{19.16 (offline)} \\
\midrule
\textbf{JASCO (ours)} & \textbf{2.380} & \textbf{83.55} & \textbf{27.48} & \textbf{19.15} \\
\bottomrule
\end{tabular*}
\endgroup
\caption{Main results at $\alpha=5\%$ on RewardBench~2.}
\label{tab:rewardbench2}
\vspace{-8pt}
\end{table}

Tables~\ref{tab:main05} and~\ref{tab:rewardbench2} show that \method{} meets the $5\%$ pooled error target on all three datasets with high coverage. Compared with selective JEV, \method{} retains substantially higher coverage with far fewer gold labels across all benchmarks. Compared with selective DeepSeek, \method{} sharply reduces Strong calls on every dataset, achieving lower error on PPE, lower gold use on RM-Bench, and higher coverage with less gold on RewardBench~2. Compared with AT, \method{} consistently delivers higher coverage with fewer Strong calls and fewer gold labels. Furthermore, \method{} achieves strong per-stream target success across the 100 arrival orders, outperforming most online baselines across three datasets (Appendix~\ref{app:stream-variability}).

Against baselines requiring offline calibration, JASCO achieves higher coverage and fewer escalations than CSE on PPE and RM-Bench. On RewardBench~2, CSE retains more outputs and makes fewer stronger-judge calls, while JASCO achieves lower error. Compared with SCOPE, JASCO reduces strong calls at lower coverage on all three pools, with lower error on PPE and RewardBench~2. JASCO obtains these trade-offs using only deployment-time feedback.

\subsection{Online Adaptability (RQ2)}
\label{sec:domain-shift}
\label{app:domain-shift}
To assess robustness when the i.i.d.\ stream assumption is violated in online settings, we construct domain-sequential streams on PPE (4 domains) and RM-Bench (4 domains) at $\alpha=5\%$: in each of the 100 replays, we randomly permute the order of the four domains and shuffle items within each domain. Offline CSE and SCOPE calibrate on the matched-budget prefix from the early domain(s) and are evaluated on the remaining shifted domains, whereas \method{} adapts continuously online.

Figure~\ref{fig:domain-shift} highlights a clear stability contrast. Because offline CSE freezes its gates on early domains, domain shift induces large swings in both error and coverage across both benchmarks (reflecting both arrival order and the matched prefix budget). Offline SCOPE loses substantial coverage on RM-Bench while still escalating every item to DeepSeek. By contrast, \method{} remains stable across both datasets, keeping error below the $5\%$ target with minimal coverage drift and the lowest escalation rate among all methods.

\begin{figure*}[t]
\centering
\begin{minipage}[t]{0.38\textwidth}
 \centering
 \includegraphics[width=\linewidth]{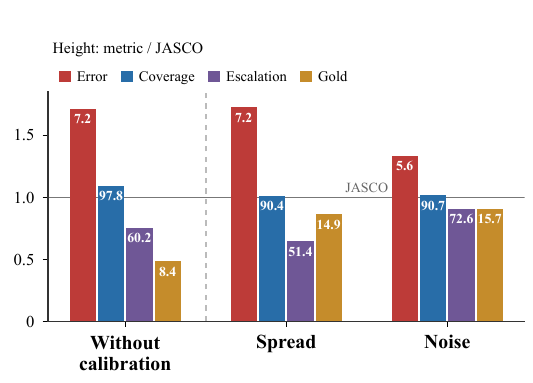}
 \par\smallskip\textbf{(a) Confidence and calibration}
\end{minipage}\hspace{14pt}
\begin{minipage}[t]{0.38\textwidth}
 \centering
 \includegraphics[width=\linewidth]{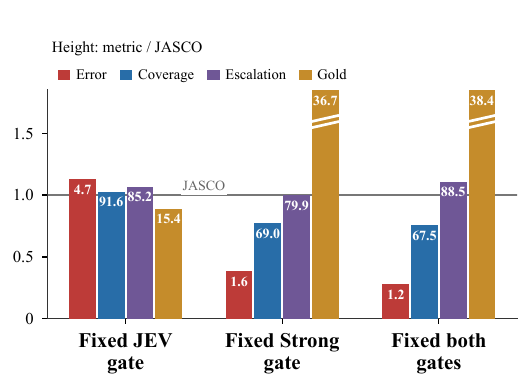}
 \par\smallskip\textbf{(b) Adaptive thresholding}
\end{minipage}
\vspace{-4pt}
\caption{Ablations on PPE at $\alpha=5\%$: confidence and calibration (left), and adaptive thresholding (right). Heights are metric ratios relative to full \method{} (gray line at 1.0); labels give actual percentages.}
\label{fig:robustness}
\label{fig:jevperturbations}
\label{fig:componentablation}
\vspace{-14pt}
\end{figure*}

\subsection{Effect of Confidence Calibration (RQ3)}
\label{sec:ablations}
We next examine online calibration and native confidence quality by ablating the first component on PPE at $\alpha=5\%$ across three settings: (1) \textbf{Without calibration}, fixing both maps at the identity; (2) \textbf{Spread}, stretching JEV's native confidence via $q'_i=\clip(\mu+2d_i+b_s,0.5,1)$; and (3) \textbf{Noise}, perturbing it via $q'_i=\clip(q_i+z_i+b_n,0.5,1)$, where $d_i=q_i-\mu$, $z_i\sim\mathcal N(0,0.1^2)$, and $b_s,b_n$ preserve the post-clipping mean $\mu$ and all verdicts (Appendix~\ref{app:meanstress}).

Figure~\ref{fig:robustness}(a) shows that removing online calibration leaves raw scores miscalibrated and drives error well above the $5\%$ target. Even with online calibration enabled, both confidence perturbations still push error above the target despite unchanged judging accuracy: distorting score quality weakens risk estimation and misleads early threshold selection, showing that reliable native confidence is essential.

\subsection{Effect of Adaptive Cascading (RQ4)}
\label{sec:componentablations}
For the second component, we investigate whether both adaptive thresholds are needed on PPE at $\alpha=5\%$ by fixing one or both gates at $1-\alpha$: \textbf{Fixed JEV gate} ($\tau_{J,t}=1-\alpha$), \textbf{Fixed Strong gate} ($\tau_{S,t}=1-\alpha$), and \textbf{Fixed both gates} ($\tau_{J,t}=\tau_{S,t}=1-\alpha$).

Figure~\ref{fig:robustness}(b) shows that fixing the JEV gate raises error and Strong calls, whereas fixing the Strong gate or both gates is overly conservative---sharply reducing coverage and more than doubling gold use. Thus, adapting the JEV gate controls escalation efficiency, while adapting the Strong gate prevents over-abstention. Additional ablations on the decaying search margin $c$ and the conservative max risk proxy $\widehat r=\max\{1-q,1-p\}$ appear in Appendices~\ref{sec:marginsweep} and~\ref{sec:riskproxy}.

\subsection{Effect of Gold Acquisition (RQ5)}
\label{sec:auditbudget}
Finally, we study how audit amount and scope affect \method{} by varying the third component on PPE at $\alpha=5\%$, comparing \textbf{no acceptance audits} ($\gamma_t=0$), \textbf{fixed rates} ($\gamma_t=5\%,10\%$), the \textbf{smooth schedule} (Equation~\ref{eq:experimentaudit}) on Strong acceptances only, and \textbf{Smooth (audit-all)}, which applies it to both JEV and Strong acceptances.

\begin{table}[t]
\centering
\begingroup
\fontsize{8}{9.5}\selectfont
\setlength{\tabcolsep}{2pt}
\renewcommand{\arraystretch}{1.04}
\begin{tabular*}{\columnwidth}{@{\extracolsep{\fill}}lrrrrr@{}}
\toprule
Audit policy & Error & Coverage & Escalation & Audit & Gold \\
\midrule
$\gamma_t=0$ & 5.509 & 93.90 & 86.87 & 0.00 & 6.10 \\
$\gamma_t=5\%$ & 4.553 & 90.69 & 83.81 & 3.66 & 12.97 \\
$\gamma_t=10\%$ & 4.425 & 90.18 & 80.39 & 7.01 & 16.83 \\
\textbf{Smooth} & \textbf{4.177} & \textbf{89.35} & \textbf{79.92} & \textbf{6.64} & \textbf{17.29} \\
Smooth (audit-all) & 4.389 & 89.86 & 78.01 & 7.62 & 17.75 \\
\bottomrule
\end{tabular*}
\endgroup
\vspace{-4pt}
\caption{Audit-budget ablation on PPE ($\alpha=5\%$).}
\label{tab:auditbudget}
\vspace{-12pt}
\end{table}

Table~\ref{tab:auditbudget} shows that removing audits ($\gamma_t=0$) drives pooled error above $5\%$ on PPE with the highest escalation rate, confirming that acceptance auditing is essential on difficult workloads. Fixed and smooth audits restore error control and reduce Strong calls, with the smooth schedule achieving the lowest error and fewer escalations than fixed rates. Extending audits to JEV acceptances (\textbf{audit-all}) raises gold use with slightly higher error, supporting Strong-only auditing. Appendices~\ref{sec:learning}--\ref{app:terra-replacement} report learning curves, target sweeps, matched-pool tests, and judge replacement.

%% file: discussion.tex
\section{Conclusion}
We introduced \method{}, a JEV-based selective judge controlling online error from deployment feedback alone. Confidence calibration, adaptive two-threshold cascading, and gold acquisition jointly decide when to accept, escalate, or abstain. Our conditional asymptotic guarantee bounds the overall error rate up to any risk underestimation, and across three benchmarks \method{} meets the target with strong coverage and efficiency.
\section*{Limitations}
First, \method{} relies on informative native confidence from the first-stage judge, and Section~\ref{sec:theory} establishes asymptotic error control under i.i.d.\ assumptions. Extending this guarantee to finite-sample bounds under distribution shift remains future work. Second, because annotation effort and API pricing vary across applications, we report gold-label usage and LLM calls separately rather than as a combined monetary cost.

\section*{Ethical Considerations}
This study reuses benchmark judgments and simulates feedback by selectively revealing existing reference labels. The safety subset may contain harmful requests or responses; no such examples are reproduced here. Automated judgments retain errors and should be evaluated against the stakes of their intended use. Any released artifacts must respect source licenses and provider terms and exclude credentials, account metadata, and restricted benchmark text.

%% file: appendix.tex
\section{JASCO Algorithm}
\label{app:algorithm}

\begin{algorithm}[H]
\caption{JASCO: online selective judging}
\label{alg:cascade}
\begin{algorithmic}[1]
\Require Stream $\mathcal D$, error target $\alpha$, margin $\delta_t\in[0,\alpha]$, gold probability $\pi_t^{\mathrm{gold}}$
\State Initialize identity maps and empty histories.
\For{each arriving item $X_t\in\mathcal D$}
 \State Set the shared search budget $\alpha_t=\alpha-\delta_t$.
 \State Query JEV; calibrate its confidence $p_{J,t}$.
 \State Select $\tau_{J,t}$ via Equation~\ref{eq:jgate}.
 \If{$p_{J,t}\ge\tau_{J,t}$}
  \State Report $\widehat Y_t=\widehat Y_{J,t}$.
 \Else
  \State Query $S$; store $q_{S,t}$ and compute $p_{S,t}$.
  \State Filter Strong history using the current JEV gate.
  \State Select $\tau_{S,t}$ via Equation~\ref{eq:jointgate}.
  \If{$p_{S,t}\ge\tau_{S,t}$}
   \State Report $\widehat Y_t=\widehat Y_{S,t}$.
  \Else
   \State Abstain.
  \EndIf
 \EndIf
 \State Draw $G_t\sim\operatorname{Bernoulli}(\pi_t^{\mathrm{gold}})$.
 \If{$G_t=1$}
  \State Obtain $Y_t$ and refit calibrators.
 \EndIf
\EndFor
\end{algorithmic}
\end{algorithm}



\section{Additional Method Details}
\subsection{Confidence Calibration}
\label{app:calibration}
Each judge has one calibration map shared across all items. We clip scores before taking the logit to avoid infinite values at 0 and 1:
\begin{align*}
 z(q)&=\logit\bigl(\clip(q,10^{-6},1-10^{-6})\bigr),\\
 p_{j,t}(q)&=\sigmoid(a_{j,t}z(q)+b_{j,t}),\quad a_{j,t}\ge0.
\end{align*}
Let $D_{j,<t}$ contain the judge's verdicts with gold labels obtained before round $t$, and let $y_{j,i}=1$ when its verdict matches gold. We fit the map by minimizing
\begin{align*}
 \min_{a\ge0,b}\;&\sum_{i\in D_{j,<t}}\ell(y_{j,i},\sigmoid(az(q_{j,i})+b))\\
 &+\tfrac12\bigl[(a-1)^2+b^2\bigr],
\end{align*}
where $\ell$ is binary cross-entropy, the log-loss used to fit logistic calibration maps \citep{kull2017beta}. The penalty keeps the map close to its initial identity when few labels are available.

Both maps start at $(a,b)=(1,0)$. After acquiring gold, we refit each map on all labeled verdicts available for that judge. The updated maps are used from the next round onward.

\subsection{Audit Probability}
The count $k_t$ in Equation~\ref{eq:experimentaudit} includes all prior stronger-stage acceptances, whether audited or not. Audited verdicts remain AI outputs; their gold labels update future calibration.

\subsection{Threshold Search and Pointwise Fallback}
\label{app:threshold-details}
For Equation~\ref{eq:jgate}, we compare grid cutoffs with $N_{J,t}(u)>0$. Among feasible cutoffs with the same maximum count, we choose the largest. At the first arrival, or if no nonempty candidate set is feasible, we instead select a cutoff using pointwise estimated risk.

Before any labels are acquired, define $q_t(u)=u$. After fitting, if $a_{J,t}>0$, invert the current logistic map using the same clipped logit $z$ as in Appendix~\ref{app:calibration}:
\[
 q_t(u)=\sigmoid\!\left(\frac{z(u)-b_{J,t}}{a_{J,t}}\right).
\]
The fallback is
\[
 \tau_{J,t}^{\mathrm{pw}}
 =\min\{u\in\mathcal G:\widehat r_{J,t}(q_t(u))\le\alpha_t\},
\]
with $\min\varnothing=+\infty$, which accepts no JEV verdicts. Before calibration, this is the smallest grid cutoff at or above $1-\alpha_t$. For a numerically zero slope ($a_{J,t}\le10^{-14}$), we treat the map as constant: we use cutoff $0$ when $\widehat r_{J,t}(0.5)\le\alpha_t$, and $+\infty$ otherwise. This handles the constant map without inversion. When $\alpha_t=0$, only zero estimated risk is feasible; an empty JEV acceptance set escalates every item.

For Equation~\ref{eq:jointgate}, a combined candidate count of zero has zero estimated risk. Equivalently, including empty sets, feasibility is
\begin{align*}
 &\widehat E_{J,t}(\tau_{J,t})+\widehat E_{S,t}(s)\\
 &\qquad\le\alpha_t\bigl(N_{J,t}(\tau_{J,t})+N_{S,t}(s)\bigr).
\end{align*}
The candidate $s=+\infty$ has $N_{S,t}=\widehat E_{S,t}=0$ and accepts no Strong verdicts. Thus a feasible JEV candidate leaves this reject-all Strong candidate feasible. We again choose the largest cutoff among feasible candidates with maximum count. Strong search includes the current call, so its first invocation already has an observed score. Filtering applies only to candidate search: all acquired labels remain available for calibration. Historical items that the current gate would escalate but were never queried by Strong contribute no Strong score.

\section{Details of the Asymptotic Analysis}
\label{app:asymptotic-proof}

\subsection{Definitions and Notation}
\label{app:asymptotic-definitions}
Throughout this analysis, $0\le\delta_t\le\alpha$, $\delta_t\to0$, and $\alpha_t=\alpha-\delta_t$. Population quantities use the limiting budget $\alpha$.
On a generic item, let $q_j,L_j$ be the potential native score and error indicator, and define
\begin{align*}
 A_j(u)&=\{p_j^\star(q_j)\ge u\},\\
 r_j^\star(q)&=\max\{1-q,1-p_j^\star(q)\}.
\end{align*}
For a fixed event $H$ on the item and a cutoff $u$, define the coverage and excess risk per arrival:
\begin{align*}
 a_j(u;H)&=\Pr(H\cap A_j(u)),\\
 B_j(u;H)&=\E[\ind_{H\cap A_j(u)}(r_j^\star(q_j)-\alpha)].
\end{align*}
This excess-risk form parallels the linearized selective loss of \citet[Section~2.3]{badshah2026scope}, with estimated risks in place of observed errors. Let $H_J=\Omega$ denote the full population. The population searches corresponding to Equations~\ref{eq:jgate} and~\ref{eq:jointgate} are
\begin{align*}
 \tau_J^\star &\in \arg\max_{u\in\mathcal G}
 \{a_J(u;H_J): B_J(u;H_J)\le0\},\\
 H_\star&=A_J(\tau_J^\star)^c,\\
 \tau_S^\star &\in \arg\max_{s\in\mathcal G\cup\{+\infty\}}
 a_S(s;H_\star)\\
 &\quad\text{s.t. } B_J(\tau_J^\star;H_J)+B_S(s;H_\star)\le0 .
\end{align*}
Let $M_J$ and $M_S$ denote the population argmax sets, and choose deterministic representatives $\tau_J^\star$ and $\tau_S^\star$, in that order. By Assumption~\ref{ass:grid-regularity}, $\tau_J^\star$ has positive coverage, and $s=+\infty$ is feasible for the Strong search.

Define the disjoint limiting report events and their probabilities by
\begin{align*}
 A_J^\star&=A_J(\tau_J^\star),&w_J&=\Pr(A_J^\star),\\
 A_S^\star&=H_\star\cap A_S(\tau_S^\star),&w_S&=\Pr(A_S^\star).
\end{align*}
Then $c_\star=w_J+w_S>0$. The true correctness functions on the populations each judge serves are
\begin{align*}
 m_J(q)&=\Pr(\widehat Y_J=Y\mid q_J=q),\\
 m_S(q)&=\Pr(\widehat Y_S=Y\mid q_S=q,H_\star).
\end{align*}
If $\Pr(H_\star)=0$, omit the Strong conditional function and its zero-weight contribution. Write
\begin{align*}
 \mathcal R_\star&=\frac{\sum_{j\in\{J,S\}}\E[\ind_{A_j^\star}L_j]}{c_\star},\\
 \bar\varepsilon&=\frac{w_J\varepsilon_J+w_S\varepsilon_S}{c_\star}.
\end{align*}

Define the normalized count $n_{j,t}(u)$ and excess risk $b_{j,t}(u)$ by
\begin{align*}
 n_{j,t}(u) &= N_{j,t}(u)/t,\\
 b_{j,t}(u) &= \bigl(\widehat E_{j,t}(u)-\alpha N_{j,t}(u)\bigr)/t .
\end{align*}
The implemented searches use the budget-adjusted excess
\[
 \widetilde b_{j,t}(u)=b_{j,t}(u)+\delta_t n_{j,t}(u).
\]
Thus JEV feasibility is $\widetilde b_{J,t}(u)\le0$; Strong feasibility is $\widetilde b_{J,t}(\tau_{J,t})+\widetilde b_{S,t}(s)\le0$.
For a fixed event $H$, let $\mathcal I_t(H)$ be the set of indices $i\le t$ whose items satisfy $H$. Write $\mathcal C_{S,t}$ for actual Strong calls and define the current JEV rejection set
\[
 \mathcal B_{J,t}=\{i\le t:p_{J,t}(q_{J,i})<\tau_{J,t}\}.
\]
Thus $\mathcal H_{S,t}=\mathcal C_{S,t}\cap\mathcal B_{J,t}$ is the filtered candidate history. Let $\triangle$ denote symmetric difference and set
\[
 d_{j,t}(H)=\frac{|\mathcal H_{j,t}\triangle\mathcal I_t(H)|}{t}.
\]
Write $\eta_{j,t}=\sup_q |p_{j,t}(q)-p_j^\star(q)|$. For $\varepsilon\ge0$, let $U_j(\varepsilon)$ be the event that the limiting calibrated score is within $\varepsilon$ of a grid point, and let $m_{j,t}(\varepsilon)$ be its sample frequency:
\begin{align*}
 U_j(\varepsilon)&=\left\{\min_{v\in\mathcal G}
       |p_j^\star(q_j)-v|\le\varepsilon\right\},\\
 m_{j,t}(\varepsilon)&=\frac1t\sum_{i=1}^t
        \ind\{U_j(\varepsilon)\text{ on item }i\}.
\end{align*}

\subsection{Auxiliary Lemmas}
\begin{lemma}[Convergence of candidate statistics]
\label{lem:candidate-convergence}
Under Assumptions~\ref{ass:stable-stream} and~\ref{ass:grid-regularity}, if $d_{j,t}(H)\to0$ almost surely, then almost surely, simultaneously for all $u\in\mathcal G\cup\{+\infty\}$,
\[
 \bigl(n_{j,t}(u),b_{j,t}(u)\bigr)
 \longrightarrow \bigl(a_j(u;H),B_j(u;H)\bigr).
\]
\end{lemma}
\begin{proof}
Let $n^\star_{j,t}(u;H)$ and $b^\star_{j,t}(u;H)$ be the same statistics computed on $\mathcal I_t(H)$ with $p_j^\star$ and $r_j^\star$. These are averages of bounded i.i.d.\ variables, so the strong law \citep[Theorem~2.4.1]{durrett2019probability} gives their respective limits $a_j(u;H)$ and $B_j(u;H)$.

Replacing the call history changes at most $t\,d_{j,t}(H)$ terms. Replacing the map changes membership only on $U_j(\eta_{j,t})$ and changes the risk of a retained term by at most $\eta_{j,t}$. Since $|\widehat r_{j,t}-\alpha|\le1$, uniformly in $u$,
\begin{align*}
 |n_{j,t}-n^\star_{j,t}| &\le d_{j,t}(H)+m_{j,t}(\eta_{j,t}),\\
 |b_{j,t}-b^\star_{j,t}| &\le d_{j,t}(H)+m_{j,t}(\eta_{j,t})+\eta_{j,t}.
\end{align*}
For each $\varepsilon=1/k$, $k\ge1$, eventually $\eta_{j,t}\le\varepsilon$. The strong law holds simultaneously for this countable family, so almost surely
\[
 \limsup_{t\to\infty}m_{j,t}(\eta_{j,t})
 \le\Pr(U_j(1/k))\downarrow0 .
\]
The last limit follows from the no-atom assumption and the finite grid. At $u=+\infty$ both candidates are empty. Since $0\le n_{j,t}(u)\le1$,
\[
 \sup_u|\widetilde b_{j,t}(u)-b_{j,t}(u)|\le\delta_t\to0.
\]
Hence the budget-adjusted excess converges to the same $B_j(u;H)$, uniformly on the finite grid.
\end{proof}

\begin{lemma}[Stability of JEV routing]
\label{lem:jev-routing-stability}
Under Assumptions~\ref{ass:stable-stream} and~\ref{ass:grid-regularity}, the selected JEV cutoff belongs to $M_J$ eventually almost surely. Moreover, almost surely,
\begin{align*}
 t^{-1}|\mathcal C_{S,t}\triangle\mathcal I_t(H_\star)|&\longrightarrow0,\\
 t^{-1}|\mathcal B_{J,t}\triangle\mathcal I_t(H_\star)|&\longrightarrow0,\\
 d_{S,t}(H_\star)&\longrightarrow 0,\\
 b_{J,t}(\tau_{J,t})&\longrightarrow B_J(\tau_J^\star;H_J).
\end{align*}
\end{lemma}
\begin{proof}
Since $d_{J,t}(H_J)=0$, Lemma~\ref{lem:candidate-convergence} applies to JEV, including its budget-adjusted excess. Assumption~\ref{ass:grid-regularity} supplies a cutoff $u_0$ with $a_J(u_0;H_J)>0$ and $B_J(u_0;H_J)<0$. Hence $N_{J,t}(u_0)>0$ and $\widetilde b_{J,t}(u_0)<0$ eventually almost surely, so the pointwise fallback is used only finitely often. For every cutoff with positive limiting coverage, $\widetilde b_{J,t}(u)$ eventually has the sign of $B_J(u;H_J)$: its nonzero limit separates feasibility from the vanishing perturbation $\delta_t n_{J,t}(u)$. Zero-coverage candidates cannot outscore a strictly feasible positive-coverage cutoff. Among the remaining feasible cutoffs, a strict population coverage gap persists on the finite grid. Hence $\tau_{J,t}\in M_J$ eventually almost surely.

The events $A_J(u)$ are nested, so for every $u\in M_J$,
\begin{align*}
 \Pr(A_J(u)\triangle A_J(\tau_J^\star))&=0,\\
 B_J(u;H_J)&=B_J(\tau_J^\star;H_J).
\end{align*}
The first equality holds on every sampled item simultaneously, in the sense that their indicators agree almost surely. For each $\varepsilon=1/k$, after an almost surely finite number $K_J(\varepsilon)$ of rounds we also have $\eta_{J,i}\le\varepsilon$. Thus a later JEV routing mismatch requires $U_J(\varepsilon)$, and
\[
 t^{-1}|\mathcal C_{S,t}\triangle\mathcal I_t(H_\star)|
 \le K_J(\varepsilon)/t+m_{J,t}(\varepsilon).
\]
The strong law followed by $\varepsilon\downarrow0$ gives convergence of the actual call history. Once $\tau_{J,t}\in M_J$, a current-gate mismatch on a historical item requires $U_J(\eta_{J,t})$. Hence
\[
 t^{-1}|\mathcal B_{J,t}\triangle\mathcal I_t(H_\star)|
 \le m_{J,t}(\eta_{J,t})\longrightarrow0,
\]
using the same shrinking-boundary argument as in Lemma~\ref{lem:candidate-convergence}. For any sets $C,B,I$, $(C\cap B)\triangle I\subseteq(C\triangle I)\cup(B\triangle I)$. Consequently,
\begin{align*}
 d_{S,t}(H_\star)
 &\le t^{-1}|\mathcal C_{S,t}\triangle\mathcal I_t(H_\star)|\\
 &\quad+t^{-1}|\mathcal B_{J,t}\triangle\mathcal I_t(H_\star)|\longrightarrow0.
\end{align*}
This establishes convergence of the filtered candidate history despite missing scores in finite streams. The excess-risk limit follows from Lemma~\ref{lem:candidate-convergence} because all cutoffs in $M_J$ have the same population excess risk.
\end{proof}

\begin{lemma}[Stability of cascade decisions]
\label{lem:decision-stability}
Under Assumptions~\ref{ass:stable-stream} and~\ref{ass:grid-regularity}, let $D_i,D_i^\star\in\{J,S,\mathrm{abstain}\}$ be the online and limiting decisions on item $i$. Then
\[
 Z_t=\frac1t\sum_{i=1}^t\ind\{D_i\ne D_i^\star\}\to0
 \quad\text{almost surely},
\]
and $\zeta_t=\E[Z_t]\to0$.
\end{lemma}
\begin{proof}
Lemma~\ref{lem:jev-routing-stability} allows us to apply Lemma~\ref{lem:candidate-convergence} with $H=H_\star$. The JEV candidate count is positive eventually, so the zero-denominator convention does not affect the limiting search. For each $s$, the implemented combined excess is
\begin{align*}
 &\widetilde b_{J,t}(\tau_{J,t})+\widetilde b_{S,t}(s)\\
 &=b_{J,t}(\tau_{J,t})+b_{S,t}(s)\\
 &\quad+\delta_t\bigl(n_{J,t}(\tau_{J,t})+n_{S,t}(s)\bigr).
\end{align*}
The last term is at most $\delta_t$, since the candidate sets are disjoint subsets of the first $t$ arrivals. Thus the sum converges to $B_J(\tau_J^\star;H_J)+B_S(s;H_\star)$. This limit is nonzero by Assumption~\ref{ass:grid-regularity}, so the feasible sets eventually coincide. Convergence of $n_{S,t}(s)$ on the finite grid then puts $\tau_{S,t}$ in $M_S$ whenever Strong is called sufficiently late. By nestedness, each $s\in M_S$ satisfies
\[
 \Pr\!\left(H_\star\cap(A_S(s)\triangle A_S(\tau_S^\star))\right)=0.
\]
Outside JEV routing mismatches, disagreements after a finite number $K_S(\varepsilon)$ of rounds therefore require $U_S(\varepsilon)$. Almost surely,
\begin{align*}
 Z_t&\le \frac{|\mathcal C_{S,t}\triangle\mathcal I_t(H_\star)|}{t}
       +\frac{K_S(\varepsilon)}{t}\\
    &\quad+m_{S,t}(\varepsilon).
\end{align*}
The first term counts historical routing mismatches, including Strong calls subsequently removed from the filtered candidate history, and tends to zero by Lemma~\ref{lem:jev-routing-stability}.
Again take $t\to\infty$ and then $\varepsilon\downarrow0$. Bounded convergence gives $\E[Z_t]\to0$ since $0\le Z_t\le1$.
\end{proof}

\subsection{Proof of Proposition~\ref{prop:asymptotic-risk}}
\begin{proof}
Lemmas~\ref{lem:candidate-convergence}--\ref{lem:decision-stability} establish positive limiting coverage and decision stability under Assumptions~\ref{ass:stable-stream} and~\ref{ass:grid-regularity}. On each limiting report event of positive probability, Assumption~\ref{ass:limiting-calibration} gives
\begin{align*}
 1-m_j(q_j)&\le1-\min\{q_j,p_j^\star(q_j)\}+\varepsilon_j\\
 &=r_j^\star(q_j)+\varepsilon_j.
\end{align*}
Conditioning on $q_J$ for JEV and on $q_S,H_\star$ for Strong, then using feasibility of the population search, yields
\begin{align*}
 c_\star(\mathcal R_\star-\alpha)
 &=\sum_{j\in\{J,S\}}\E[\ind_{A_j^\star}(L_j-\alpha)]\\
 &=\sum_{j\in\{J,S\}}\E[\ind_{A_j^\star}(1-m_j(q_j)-\alpha)]\\
 &\le B_J(\tau_J^\star;H_J)+B_S(\tau_S^\star;H_\star)\\
 &\quad+w_J\varepsilon_J+w_S\varepsilon_S\\
 &\le c_\star\bar\varepsilon.
\end{align*}
If $\Pr(H_\star)=0$, the Strong term is zero without conditioning. Dividing by $c_\star>0$ gives $\mathcal R_\star\le\alpha+\bar\varepsilon$.

Let $R_i=A_i$ denote the report indicator on item $X_i$, set $V_i=R_i L_i$, and let $R_i^\star,V_i^\star$ be their limiting-cascade counterparts. Set $W_i=V_i-\mathcal R_\star R_i$ and $W_i^\star=V_i^\star-\mathcal R_\star R_i^\star$. Since these centered terms lie in an interval of length one, and the two decisions give the same verdict when they agree,
\begin{align*}
 |R_i-R_i^\star| &\le \ind\{D_i\ne D_i^\star\},\\
 |W_i-W_i^\star| &\le \ind\{D_i\ne D_i^\star\}.
\end{align*}
Using $\E[R_i^\star]=c_\star$ and $\E[W_i^\star]=0$ yields
\[
 C_t\ge c_\star-\zeta_t,\qquad
 \left|\frac1t\sum_{i=1}^t \E[W_i]\right|\le\zeta_t.
\]
For $\zeta_t<c_\star$, division by $C_t$ gives
\[
 |\mathcal R_t-\mathcal R_\star|
 \le\frac{\zeta_t}{c_\star-\zeta_t}=o(1),
\]
which proves Equation~\ref{eq:asymptotic-remainder} and $\mathcal R_t\to\mathcal R_\star$ by Lemma~\ref{lem:decision-stability}. Here $\zeta_t$ denotes decision disagreement, while $\delta_t$ is the search margin.

For the empirical rate, $|V_i-V_i^\star|\le\ind\{D_i\ne D_i^\star\}$. The same lemma and the strong law for the fixed cascade give almost surely
\begin{align*}
 t^{-1}\sum_{i=1}^t(R_i,V_i)
 &=t^{-1}\sum_{i=1}^t(R_i^\star,V_i^\star)+o(1)\\
 &\longrightarrow(c_\star,c_\star\mathcal R_\star).
\end{align*}
Since $c_\star>0$, the empirical ratio converges almost surely to $\mathcal R_\star$.

Finally, either $p_j^\star(q_j)\le m_j(q_j)$ or $q_j\le m_j(q_j)$ on a limiting report event implies $\min\{q_j,p_j^\star(q_j)\}\le m_j(q_j)$ there. Thus, if this holds for both nonzero-weight report regions, $\bar\varepsilon=0$ and the expected and empirical error rates converge to $\mathcal R_\star\le\alpha$. More generally, a native-confidence bound $q_j-m_j(q_j)\le\varepsilon_j^q$ gives
\[
 1-m_j(q_j)\le1-q_j+\varepsilon_j^q
 \le r_j^\star(q_j)+\varepsilon_j^q.
\]
Hence $\varepsilon_j=\varepsilon_j^q$ is admissible without requiring accurate recalibrated probabilities. The original condition $p_j^\star(q_j)-m_j(q_j)\le\varepsilon_j$ is also sufficient, since the minimum is no larger than $p_j^\star(q_j)$.
\end{proof}

\begin{corollary}[Average risk gaps]
\label{cor:mean-risk-gap}
Under Assumptions~\ref{ass:stable-stream} and~\ref{ass:grid-regularity}, let $w_j$, $c_\star$, and $A_j^\star$ be as in Proposition~\ref{prop:asymptotic-risk}. Define
\[
 d_j=\E[L_j-r_j^\star(q_j)\mid A_j^\star]
\]
when $w_j>0$, and set $d_j=0$ otherwise. Then
\[
 \mathcal R_\star\le\alpha+\bar d,\qquad
 \bar d=\frac{w_Jd_J+w_Sd_S}{c_\star}.
\]
Both $\mathcal R_t$ and the empirical report error converge to $\mathcal R_\star$, the latter almost surely. Let $I_{j,i}=\ind\{D_i=j\}$. For $w_j>0$, the gap on actual stage-$j$ reports satisfies, almost surely,
\[
 \widehat d_{j,t}:=
 \frac{\sum_{i\le t}I_{j,i}[L_{j,i}-\widehat r_{j,i}(q_{j,i})]}
 {\sum_{i\le t}I_{j,i}}
 \longrightarrow d_j.
\]
The gaps are signed: conservative estimates in one stage can offset underestimation in the other. Assumption~\ref{ass:limiting-calibration} is sufficient for $d_j\le\varepsilon_j$ but is not needed for this corollary.
\end{corollary}
\begin{proof}
Population risk feasibility gives
\[
 \sum_j\E[\ind_{A_j^\star}r_j^\star(q_j)]\le\alpha c_\star.
\]
By the definition of $d_j$,
\begin{align*}
 c_\star\mathcal R_\star
 &=\sum_j\E[\ind_{A_j^\star}r_j^\star(q_j)]
   +\sum_j w_jd_j\\
 &\le\alpha c_\star+\sum_jw_jd_j.
\end{align*}
Divide by $c_\star>0$. Lemmas~\ref{lem:candidate-convergence}--\ref{lem:decision-stability} and the disagreement argument in the preceding proof establish convergence of expected and empirical report error using only Assumptions~\ref{ass:stable-stream} and~\ref{ass:grid-regularity}.

For the stage gaps, let $F_{j,i}=\ind\{D_i=j\}[L_{j,i}-\widehat r_{j,i}(q_{j,i})]$ and let $F_{j,i}^\star$ use the limiting decision and risk map. Since losses and risks lie in $[0,1]$,
\[
 \frac1t\sum_{i\le t}|F_{j,i}-F_{j,i}^\star|
 \le 2Z_t+\frac1t\sum_{i\le t}\eta_{j,i}\longrightarrow0
\]
almost surely, by decision stability, uniform map convergence, and Ces\`aro averaging. The strong law gives $t^{-1}\sum_iF_{j,i}^\star\to w_jd_j$ and the actual report frequency converges to $w_j$. Dividing proves $\widehat d_{j,t}\to d_j$ for $w_j>0$. Finally, conditioning the pointwise condition on $A_j^\star$ gives $d_j\le\varepsilon_j$.
\end{proof}

\subsection{Calibration under Selective Feedback}
\label{app:feedback-consistency}
We relate the fitted maps to the calibration assumptions. Let $h_i$ indicate escalation, and let $\mathcal F_{i-1}$ contain past observations and feedback. Before gold is revealed, an escalated item receives gold with probability $\pi_i=1$ after abstention and $\pi_i=\gamma_i$ after Strong acceptance. Under Equation~\ref{eq:experimentaudit},
\[
 \pi_i\ge p_{\min}>0\quad\text{whenever }h_i=1.
\]
Thus every Strong call has a positive chance of correctness feedback, including accepted verdicts. Among infinitely many Strong calls, the observed-gold fraction has almost-sure lower limit at least $p_{\min}$: apply the martingale strong law to the bounded differences $G_i-\pi_i$ indexed by successive Strong calls. The audit coin is independent of correctness conditional on the information available before auditing.

For the logistic fit, put $x_{j,i}=(z(q_{j,i}),1)^\top$, $\theta=(a,b)^\top$, $\theta_0=(1,0)^\top$, and $p_\theta(q)=\sigmoid(\theta^\top x(q))$, with the clipping function $z$ from Appendix~\ref{app:calibration}. The potential correctness label is $y_{j,i}=\ind\{\widehat Y_{j,i}=Y_i\}$. Only terms with $G_i=1$ are used in the objective:
\[
 Q_{j,t}(\theta)=\sum_{i<t}G_i\ell(y_{j,i},p_\theta(q_{j,i}))
       +\tfrac12\|\theta-\theta_0\|^2.
\]

\begin{lemma}[Sufficient conditions for logistic consistency]
\label{lem:feedback-consistency}
For a judge $j$, suppose its target correctness function is $p_{\theta_j^\star}$ for a finite deterministic parameter $\theta_j^\star$ with nonnegative slope. Suppose the acquired feedback preserves this conditional mean:
\[
 \E\!\left[G_i\bigl(y_{j,i}-p_{\theta_j^\star}(q_{j,i})\bigr)
       \mid\mathcal F_{i-1},q_{j,i}\right]=0.
\]
Assume also that, almost surely, for some $\lambda>0$ and all sufficiently large $t$,
\[
 \lambda_{\min}\!\left(\frac1t\sum_{i<t}G_i x_{j,i}x_{j,i}^\top\right)\ge\lambda.
\]
Then the minimizer $\widehat\theta_{j,t}$ of $Q_{j,t}$ over $a\ge0$ converges almost surely to $\theta_j^\star$, and $p_{j,t}$ converges uniformly to $p_{\theta_j^\star}$.
\end{lemma}
\begin{proof}
Fix $j$ and suppress its index. Clipping bounds $\|x_i\|$ by a constant $M$. The conditional-mean assumption makes $G_i x_i(p_{\theta^\star}(q_i)-y_i)$ a bounded martingale difference. Its strong law gives
\begin{align*}
 \frac{\nabla Q_t(\theta^\star)}{t}
 &=\frac1t\sum_{i<t}G_i x_i(p_{\theta^\star}(q_i)-y_i)\\
 &\quad+\frac{\theta^\star-\theta_0}{t}\longrightarrow0.
\end{align*}
On the unit ball about $\theta^\star$, bounded features and finite parameters give a constant $\kappa>0$ with $w_i(\theta):=p_\theta(q_i)(1-p_\theta(q_i))\ge\kappa$. Consequently, eventually almost surely,
\begin{align*}
 \frac{\nabla^2 Q_t(\theta)}{t}
 &=\frac1t\sum_{i<t}G_i w_i(\theta)x_ix_i^\top+\frac{I}{t}\\
 &\succeq\kappa\lambda I.
\end{align*}
For every feasible $d$ with $\|d\|=1$, Taylor's formula therefore yields
\begin{align*}
 &\frac{Q_t(\theta^\star+d)-Q_t(\theta^\star)}{t}\\
 &\qquad\ge-\left\|\frac{\nabla Q_t(\theta^\star)}t\right\|
       +\tfrac12\kappa\lambda>0
\end{align*}
eventually. Convexity puts the minimizer inside this ball. Set $d_t=\widehat\theta_t-\theta^\star$. The constrained first-order condition and the same Hessian bound imply
\[
 \kappa\lambda\|d_t\|^2
 \le-\frac{\nabla Q_t(\theta^\star)^\top d_t}{t}
 \le\left\|\frac{\nabla Q_t(\theta^\star)}t\right\|\|d_t\|.
\]
Hence $d_t\to0$. Since the sigmoid is $1/4$-Lipschitz,
\[
 \sup_{q\in[0,1]}|p_{\widehat\theta_t}(q)-p_{\theta^\star}(q)|
 \le\tfrac14 M\|d_t\|\longrightarrow0.
\]
\end{proof}

The conditional-mean requirement holds when, given a judge's score, feedback selection carries no additional information about its correctness and the logistic model represents the target conditional mean. The information condition requires labeled scores that identify both slope and intercept. For Strong, $p_{\min}>0$ supplies labels throughout its queried population, but neither condition follows from label counts alone. For JEV, extrapolation from escalated items to its accepted region additionally requires the same score--correctness relationship to hold there. Its accepted items have zero gold probability under the current policy.

AT addresses selection bias using inverse-probability-weighted gradients \citep[Section~3.2]{gibbs2026auditing}, following the broader importance-weighting principle \citep{beygelzimer2009importance}. On a Strong call, for any bounded loss $f_i$ fixed before the audit coin conditional on the latent label,
\[
 \E\!\left[\frac{G_i}{\pi_i}f_i\mid\mathcal I_i,y_{S,i}\right]=f_i,
\]
where $\mathcal I_i$ is the pre-gold information. This permits unbiased loss or gradient estimates on the Strong-call population. The implemented fit is unweighted; importing AT's weighted update would change the learning rule. Weighting also cannot recover JEV feedback where the gold probability is zero.

\paragraph{Relation to Proposition~\ref{prop:asymptotic-risk}.}
Lemma~\ref{lem:feedback-consistency} gives sufficient conditions for map convergence and the exact-calibration special case of Assumption~\ref{ass:limiting-calibration}. Accumulating gold alone establishes neither correct logistic specification nor valid extrapolation to JEV's accepted region. Without structural assumptions, correctness in regions with no acquired-label support cannot be identified from feedback alone. Auditing JEV acceptances with positive probability would provide this support, while model specification and convergence would still require justification. Proposition~\ref{prop:asymptotic-risk} also permits conservative native confidence to protect the risk estimate when the learned map is inaccurate. This alternative still requires a native-confidence bound on the limiting report region and map convergence for decision stability. Appendix~\ref{app:jev-acceptance-risk} evaluates the corresponding average discrepancies on actual JEV reports.

\section{Experimental and Inference Details}
\label{app:protocol}
\label{app:baselines}
\subsection{Datasets and Replay Protocol}
\paragraph{PPE.}
Our PPE Correctness pool contains 1,547 pairs: 314 instruction, 500 knowledge, 430 mathematics, and 303 STEM items \citep{frick2025ppe}. Each pair contains a prompt, two responses, and a gold label identifying the correct response.

\paragraph{RM-Bench.}
We use 1,097 prompts: 129 chat, 529 mathematics, 282 safety-refuse, and 157 safety-response items \citep{liu2025rmbench}. Each prompt has one chosen/rejected response pair, with response styles determined by the saved pairing metadata.

\paragraph{RewardBench 2.}
We use 1,863 prompts across six domains \citep{malik2025rewardbench2}. For each prompt, we randomly select one chosen response and one rejected response before judge inference.

\paragraph{Swapped-order aggregation.}
LLM judges can favor a response because of its position \citep{zheng2023judging}. To reduce this bias, we judge each pair in both response orders, align probabilities to the original response identities, and average them. The response with the higher average probability is the verdict, and its probability is the confidence. If the averages tie, we obtain explicit forced-choice verdicts in both orders and aggregate again; a remaining tie uses the first-order verdict with confidence $0.5$.

\paragraph{Replay and randomness.}
All experiments reuse cached judge outputs. Each online policy starts without gold for every stream, and JASCO's calibrators reset to the identity. We use 100 arrival orders with seeds 20261028 through 20261127. Compared policies share each order and the audit uniform at each arrival, generated with NumPy \texttt{SeedSequence([20261031, seed, 7301])}. Each policy acquires gold according to its own decisions.

\paragraph{Search margin.}
Every adaptive JASCO search uses $\alpha_t=\max\{0,\alpha-0.1/\sqrt t\}$, with $t$ counting arrivals from one. This rule applies at every error target and under the audit, confidence, risk-proxy, and judge-replacement controls; fixed-gate controls retain their stated fixed cutoffs. Reported error and stream success are evaluated against the nominal $\alpha$.

\paragraph{Audit schedule.}
\label{app:audit-schedule}
Let $d=p_{\max}-p_{\min}$. We set the decay scale by the excess audit probability above the $p_{\min}$ floor:
\[
 \int_0^\infty d\exp[-(x/\tau_a)^2]\,dx
 =\frac{d\tau_a\sqrt{\pi}}{2}=50.
\]
Thus $\tau_a=50/(d\sqrt{\pi}/2)$ is determined by the two endpoint probabilities and a nominal excess budget of 50 labels. The integral is a continuous approximation to extra expected audits over the full schedule. For $K$ discrete acceptance opportunities, the excess probability sum is at most $50+d$, since the decreasing curve's sum is bounded by its integral plus its initial value. With our endpoints this is $50.25$; a finite stream can use less. This excess is additional to baseline acceptance audits, and abstention labels are counted separately.

\subsection{Non-selective Baselines}
\textbf{JEV} and \textbf{DeepSeek} report their verdicts on every item. \textbf{Fixed threshold} uses the single-gate JEV-first routing rule of \citet{li2026jev}, but sets the cutoff to $1-\alpha$ without a labeled selection set. It accepts JEV when $q_J\ge1-\alpha$ and otherwise reports DeepSeek's verdict. These methods acquire no gold.

\subsection{Selective Baselines}
\paragraph{Single-judge selection.}
The selective \textbf{JEV} and \textbf{DeepSeek} baselines each use one judge and the monotone logistic calibrator like \method{}. Each accepts the largest confidence tail whose average risk $\max\{1-q,1-p\}$ is at most $\alpha_t$. Both abstentions and smooth acceptance audits provide gold. The audit schedule counts the selected judge's prior acceptances. Like JASCO, each selector observes the current score before choosing its threshold. Gold is revealed only after the decision, and audited verdicts remain AI reports.

\paragraph{Online auditing.}
\label{app:atdetails}
\textbf{AT} uses DeepSeek on every item and updates a native-confidence acceptance threshold from reviewed judgments \citep{gibbs2026auditing}. We retain the original threshold update with initial threshold $0.5$, step size $\eta=0.01$, and acceptance-audit probability $\gamma=0.05$. Referrals count as abstentions. Audited acceptances retain their AI verdicts. Both referrals and audits count toward gold use.

The original objective is the fraction of model errors that escape review:
\[
 \operatorname{Err}_{\mathrm{AT}}(t)=
 \frac{\E[\sum_{i=1}^{t}e_i(1-H_i)]}{\E[\sum_{i=1}^{t}e_i]},
\]
where $e_i$ indicates an incorrect model proposal and $H_i$ indicates expert review. Its denominator counts all model errors; our Error metric divides incorrect AI outputs by all reported AI outputs, including audited acceptances. We apply AT's online updates to judging and evaluate the resulting policy under our common metrics. It therefore compares feedback-driven threshold adaptation, while its original error-control guarantee concerns a different ratio.

\paragraph{Offline CSE.}
\label{app:csedetails}
We use the released calibration and decision rules of \citet{jung2025trust}, with JEV before DeepSeek. We regard native probabilities as confidence. The official search uses a binomial error bound to choose fixed thresholds. We retain its 5,000-point grid, minimum support of 30 items, per-stage $\delta=0.1$, and fallback rules.

For each dataset, CSE receives a random calibration prefix of $n_{\mathrm{cal}}$ items, where $n_{\mathrm{cal}}$ is JASCO's mean total gold count rounded up. These are equally sized label budgets, not the same items labeled by JASCO. CSE freezes its gates after calibration and acquires no test-time gold. Its error, coverage, and escalation are measured on the remaining test items.

\paragraph{Offline SCOPE.}
We apply the selective threshold rule of \citet{badshah2026scope} to DeepSeek alone. Its bidirectional preference entropy is
\[
 s_i=-q_{S,i}\log q_{S,i}-(1-q_{S,i})\log(1-q_{S,i}).
\]
Entropy is symmetric, so the selected response's probability gives the same score as the aligned A/B preference probability. We use cached swapped-order probabilities; the original paper extracts probabilities from A/B token logits, whereas our DeepSeek prompt elicits them directly.

SCOPE receives exactly CSE's calibration prefix and gold budget: 268 PPE, 132 RM-Bench, and 357 RewardBench~2 items. Among distinct calibration scores and the all-accept endpoint $\log2$, we choose the largest threshold $\lambda$ satisfying
\[
 \sum_{i\in\mathcal D_{\mathrm{cal}}}
 \ind\{s_i\le\lambda\}(e_i-\alpha)\le-1.
\]
We check all candidates, including ties together, and abstain everywhere if none is feasible. The frozen rule accepts test judgments with $s_i\le\lambda$, calls DeepSeek on every test item, and obtains no test-time gold. Test metrics and offline gold accounting follow CSE's protocol.

\section{Supplementary Experiments}
\renewcommand{\topfraction}{0.9}
\renewcommand{\dbltopfraction}{0.9}
\renewcommand{\textfraction}{0.07}
\renewcommand{\floatpagefraction}{0.7}
\renewcommand{\dblfloatpagefraction}{0.7}
\setcounter{dbltopnumber}{3}
\setcounter{totalnumber}{5}
\subsection{Pooled Error and Stream Success}
\label{app:stream-variability}
We report pooled error and the fraction of the 100 replays that meet the error target. For replay $m$, let $V^{(m)}$ and $M^{(m)}$ be its incorrect and total AI reports. The success rate is
\[
 \begin{aligned}
 \mathrm{Success}&=\frac{1}{100}\sum_{m=1}^{100} \mathbf{1}\{\dfrac{V^{(m)}}{M^{(m)}}\le\alpha\}.
 \end{aligned}
\]

\begin{table*}[tp]
\centering
\small
\setlength{\tabcolsep}{4pt}
\begin{tabular*}{\textwidth}{@{\extracolsep{\fill}}lrrrrrr@{}}
\toprule
Method & \multicolumn{2}{c}{PPE} & \multicolumn{2}{c}{RM-Bench} & \multicolumn{2}{c}{RewardBench~2} \\
\cmidrule(lr){2-3}\cmidrule(lr){4-5}\cmidrule(lr){6-7}
 & Pooled error & Success & Pooled error & Success & Pooled error & Success \\
\midrule
Selective JEV & 4.689 & 65 & 4.154 & 86 & 2.070 & 100 \\
Selective DeepSeek & 4.731 & 51 & 3.948 & 100 & 2.122 & 100 \\
AT & 5.231 & 42 & 3.975 & 98 & 4.146 & 78 \\
Offline CSE & 2.861 & 98 & 0.425 & 100 & 3.705 & 85 \\
Offline SCOPE & 4.758 & 55 & 3.878 & 81 & 4.697 & 62 \\
\midrule
\textbf{\method{} (ours)} & \textbf{4.177} & \textbf{74} & \textbf{4.177} & \textbf{88} & \textbf{2.380} & \textbf{100} \\
\bottomrule
\end{tabular*}
\caption{Pooled error and per-stream success rate at $\alpha=5\%$ over 100 arrival orders (percentages). Success is the fraction of replays with final report error at most $5\%$.}
\label{tab:stream-variability}
\end{table*}

Our target is $\mathcal R_t=\mathbb E[V_t]/\mathbb E[M_t]$: expected incorrect reports divided by expected total AI reports. Pooling counts across replays estimates this ratio, whereas success rate measures how often an individual replay meets the target.

Table~\ref{tab:stream-variability} compares both online and offline selective methods. On PPE, \method{} achieves a substantially higher success rate than all online baselines. Across all three datasets, \method{} exceeds offline SCOPE in stream success, and also surpasses offline CSE on RewardBench~2. On RM-Bench, selective DeepSeek, AT, and CSE succeed more often, while \method{} uses fewer Strong calls and higher coverage than CSE (Table~\ref{tab:main05}). All methods have nonzero report counts in every replay.

\subsection{Effect of the Search Margin}
\label{sec:marginsweep}
To test whether the decaying risk margin $\delta_t=\min\{\alpha,c/\sqrt t\}$ is important and how it governs conservatism, we vary $c\in\{0,0.1,0.2\}$ on PPE at $\alpha=5\%$.

\begin{table}[tbp]
\centering
\begingroup
\fontsize{8}{9.5}\selectfont
\setlength{\tabcolsep}{2pt}
\renewcommand{\arraystretch}{1.12}
\begin{tabular*}{\columnwidth}{@{\extracolsep{\fill}}lrrrr@{}}
\toprule
Margin $c$ & Error & Coverage & Escalation & Gold  \\
\midrule
$c=0$ & 4.760 & 91.37 & 76.43 & 15.21  \\
\textbf{$\boldsymbol{c=0.1}$} & \textbf{4.177} & \textbf{89.35} & \textbf{79.92} & \textbf{17.29}  \\
$c=0.2$ & 3.908 & 87.54 & 80.65 & 19.04 \\
\bottomrule
\end{tabular*}
\endgroup
\caption{Effect of the decaying search margin $\delta_t=\min\{\alpha,c/\sqrt t\}$ on PPE at $\alpha=5\%$.}
\label{tab:marginsweep}
\end{table}

Table~\ref{tab:marginsweep} shows that even without a margin ($c=0$), pooled error remains below $5\%$; increasing $c$ smoothly lowers pooled error at a modest cost in coverage and gold. Users can thus adjust $c$ to match their desired level of conservatism.

\subsection{Risk-Proxy Ablation}
\label{sec:riskproxy}
To test whether the conservative max risk proxy $\widehat r=\max\{1-q,1-p\}$ is necessary, we replace it with calibrated risk alone ($1-p$) or native risk alone ($1-q$) on PPE and RM-Bench at $\alpha=5\%$, keeping all other settings unchanged.

\begin{figure}[tbp]
\centering
\includegraphics[width=0.92\columnwidth]{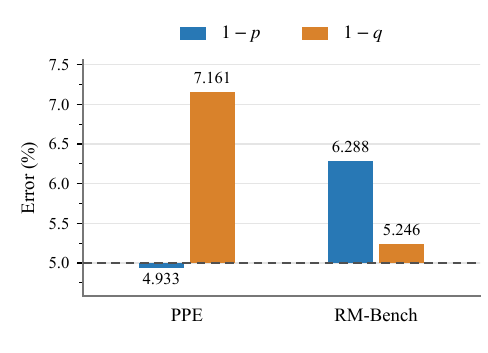}
\caption{Risk-proxy ablations on PPE and RM-Bench at $\alpha=5\%$. Bars extend from the dashed $5\%$ target to the observed error.}
\label{fig:riskproxy}
\end{figure}

Figure~\ref{fig:riskproxy} shows that neither single source suffices across both pools: native risk alone exceeds $5\%$ on both PPE and RM-Bench, while calibrated risk alone exceeds $5\%$ on RM-Bench and remains close to the boundary on PPE. Retaining the native-risk floor via $\max\{1-q,1-p\}$ prevents optimistic calibration updates from underestimating error while still allowing calibrated risk to tighten decisions when correctness is lower.

\subsection{Learning with More Arrivals}
\label{sec:learning}
To examine cold-start behavior and online adaptation across arrivals, we track cumulative error, disjoint 100-arrival block error, and block gold use on PPE and RM-Bench at $\alpha=5\%$.

\begin{figure*}[tp]
\centering
\includegraphics[width=\textwidth]{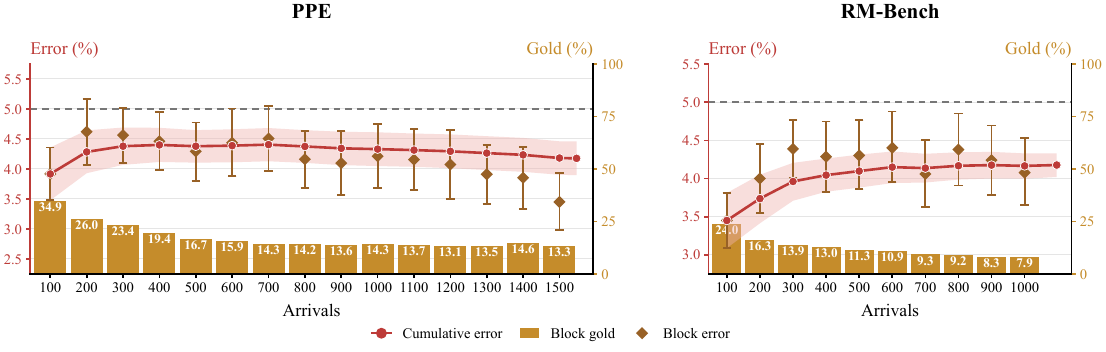}
\caption{Learning from arrivals on PPE and RM-Bench at $\alpha=5\%$. Red shading and brown vertical intervals give pointwise 95\% order-bootstrap intervals for cumulative and block error. Gold bars show label use in each 100-arrival block. The dashed line marks the target.}
\label{fig:online05}
\end{figure*}

Figure~\ref{fig:online05} shows that cumulative error stays below the $5\%$ target at all plotted checkpoints on both datasets, showing low pooled error from the early checkpoints onward. Meanwhile, block gold use declines substantially after cold start as calibration stabilizes and the search budget $\alpha_t$ relaxes toward $\alpha$ as $\delta_t$ decays to zero.

\subsection{Varying the Error Target}
\label{sec:targetsweep}
To test whether \method{} supports different levels of $\alpha$, we evaluate it at $\alpha\in\{5\%,10\%,15\%\}$ on all three datasets, keeping the same margin constant $c=0.1$ and smooth audit schedule.

\begin{figure}[tbp]
\centering
\includegraphics[width=\columnwidth]{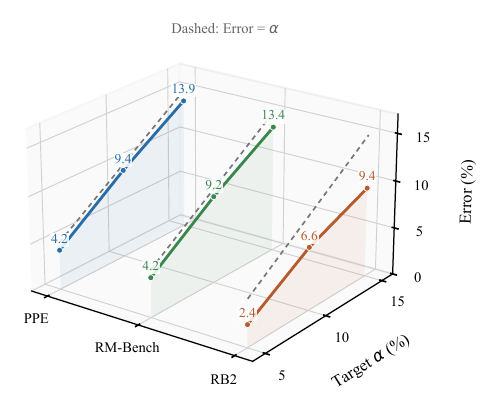}
\caption{\method{} error across three datasets and targets. Each gray dashed line marks Error $=\alpha$.}
\label{fig:targetsweep}
\end{figure}

Figure~\ref{fig:targetsweep} shows that pooled error remains below the target at all nine operating points. On PPE and RM-Bench, error rises smoothly with the allowed budget, while RewardBench~2 remains further below the looser targets. These pooled results support error control across the tested target levels.

\subsection{Operating-Point Trade-offs Across Targets}
\label{app:tradeoffs}
\begin{figure*}[tp]
\centering
\includegraphics[width=\textwidth]{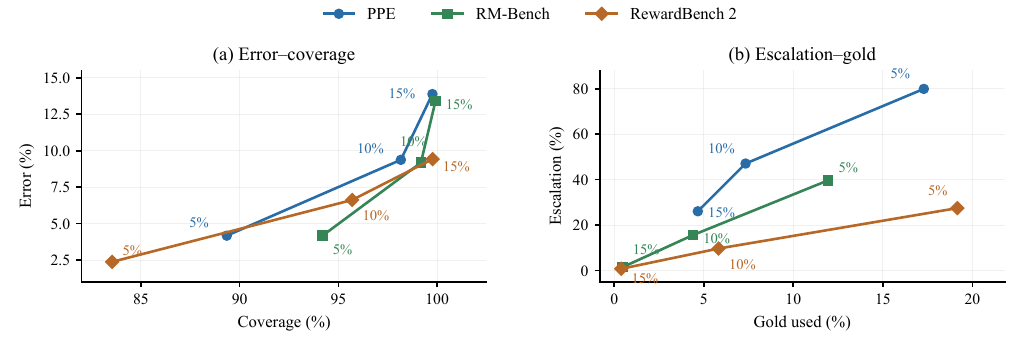}
\caption{\method{} operating-point trade-offs across $\alpha\in\{5\%,10\%,15\%\}$ on PPE, RM-Bench, and RewardBench~2. Left: overall performance (error vs.\ coverage). Right: resource costs (strong-judge escalation vs.\ human gold use).}
\label{fig:tradeoffs}
\end{figure*}

To examine how performance and resource consumption co-vary as the error target relaxes across $\alpha\in\{5\%,10\%,15\%\}$, Figure~\ref{fig:tradeoffs} plots overall judging performance (error vs.\ coverage) alongside both cost dimensions (escalation vs.\ gold use) on all three datasets.

Figure~\ref{fig:tradeoffs} shows consistent trade-offs on every benchmark: relaxing $\alpha$ from $5\%$ to $15\%$ pushes automated coverage close to $100\%$ while simultaneously cutting both strong-judge escalations and human gold labels sharply.

\subsection{Calibration Diagnostics and Acceptance-Region Risk}
\label{app:calibrationdiagnostics}
\label{app:jev-acceptance-risk}
We test how feedback changes Strong's estimates of verdict correctness on PPE at $\alpha=5\%$, comparing its calibrated probability $p_{S,t}(q_{S,t})$ with native confidence $q_{S,t}$ on the same actually escalated items in disjoint 100-arrival blocks. For each evaluated Strong verdict with correctness $y_i=\ind\{\widehat Y_{S,i}=Y_i\}$, we measure probability prediction error using the Brier score:
\[
 \operatorname{Brier}=\frac1m\sum_{i=1}^{m}(p_i-y_i)^2,
\]
where lower is better.

\begin{figure*}[tp]
\centering
\includegraphics[width=0.9\textwidth]{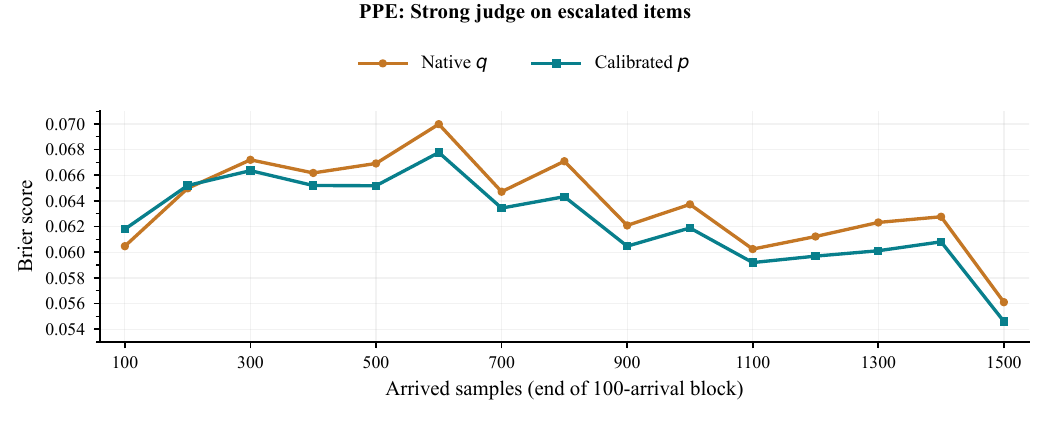}
\caption{Strong's predecision Brier score on PPE at $\alpha=5\%$ in disjoint 100-arrival blocks. Native and calibrated probabilities are evaluated on the same actual escalations and averaged over 100 arrival orders. The final incomplete block is omitted.}
\label{fig:calibration}
\end{figure*}

Figure~\ref{fig:calibration} shows that calibrated Brier is lower than the native-score reference in every block after the first 200 arrivals, supporting feedback-driven updates to Strong's correctness probabilities.

\begin{table*}[tp]
\centering
\begingroup
\fontsize{8}{9.5}\selectfont
\setlength{\tabcolsep}{4pt}
\renewcommand{\arraystretch}{1.05}
\begin{tabular}{llrrrrrc}
\toprule
Dataset & Reports from & Coverage & Items & Reports & $\bar L$ & $\bar r$ & $\widehat\Delta$ (95\% CI) \\
\midrule
PPE & JEV & 20.08 & 646 & 31,068 & 3.360 & 4.088 & $-0.727\ [-1.998,0.649]$ \\
 & Strong & 69.27 & 1,491 & 107,160 & 4.414 & 4.326 & $+0.088\ [-0.861,1.132]$ \\
 & Combined & 89.35 & 1,537 & 138,228 & 4.177 & 4.273 & $-0.096\ [-0.924,0.790]$ \\
\midrule
RM-Bench & JEV & 60.31 & 805 & 66,159 & 3.824 & 4.265 & $-0.441\ [-1.621,0.890]$ \\
 & Strong & 33.89 & 794 & 37,178 & 4.804 & 4.491 & $+0.313\ [-1.303,2.086]$ \\
 & Combined & 94.20 & 1,084 & 103,337 & 4.177 & 4.347 & $-0.170\ [-1.178,0.905]$ \\
\bottomrule
\end{tabular}
\endgroup
\caption{Acceptance-region risk by stage and for all reports. Coverage and risks are percentages; $\widehat\Delta=\bar L-\bar r$ and its bracketed 95\% item-cluster bootstrap interval (4,000 draws) are percentage points. Negative discrepancies indicate conservative average estimates.}
\label{tab:jev-acceptance-risk}
\end{table*}

Because gold feedback comes only from escalated items, we separately check whether \method{}'s risk estimates match observed error on accepted reports (Table~\ref{tab:jev-acceptance-risk}). For any report set $\mathcal U\in\{\mathcal A_J,\mathcal A_S,\mathcal A\}$, we compare pooled observed error $\bar L(\mathcal U)$ with pooled predecision estimated risk $\bar r(\mathcal U)$, yielding discrepancy $\widehat\Delta(\mathcal U)=\bar L(\mathcal U)-\bar r(\mathcal U)$. Table~\ref{tab:jev-acceptance-risk} shows that JEV's estimates are conservative on average while Strong slightly underestimates error; combining stages yields conservative average estimates on both pools, with all item-cluster bootstrap intervals containing zero (finite-stream counterparts of Corollary~\ref{cor:mean-risk-gap}).

\begin{table*}[tp]
\centering
\begingroup
\fontsize{8}{9.5}\selectfont
\setlength{\tabcolsep}{2.5pt}
\renewcommand{\arraystretch}{1.05}
\begin{tabular*}{\textwidth}{@{\extracolsep{\fill}}l*{4}{r}@{\hspace{8pt}}*{4}{r}@{\hspace{8pt}}*{4}{r}@{}}
\toprule
Method & \multicolumn{4}{c}{PPE} & \multicolumn{4}{c}{RM-Bench} & \multicolumn{4}{c}{RewardBench~2} \\
\cmidrule(lr){2-5}\cmidrule(lr){6-9}\cmidrule(lr){10-13}
 & Err. & Cov. & Esc. & Gold & Err. & Cov. & Esc. & Gold & Err. & Cov. & Esc. & Gold \\
\midrule
CSE & 2.861 & 84.17 & 87.28 & 17.32 & 0.425 & 55.12 & 74.85 & 12.03 & 3.705 & 87.82 & 21.03 & 19.16 \\
SCOPE & 4.758 & 93.73 & 100.00 & 17.32 & 3.878 & 96.44 & 100.00 & 12.03 & 4.697 & 92.58 & 100.00 & 19.16 \\
\textbf{\method{}} & \textbf{4.128} & \textbf{89.83} & \textbf{81.03} & \textbf{17.29} & \textbf{4.259} & \textbf{95.06} & \textbf{38.73} & \textbf{11.94} & \textbf{2.508} & \textbf{84.50} & \textbf{26.44} & \textbf{19.15} \\
\bottomrule
\end{tabular*}
\endgroup
\caption{Matched-test-pool results at $\alpha=5\%$ (percentages). Error (Err.), coverage (Cov.), and escalation (Esc.) use the shared post-prefix test pool; Gold counts all labels over the full stream.}
\label{tab:commonsuffix}
\end{table*}

\subsection{Evaluation on a Matched Test Pool}
\label{app:commonsuffix}
To verify that main-table comparisons do not depend on different evaluation pools, we evaluate \method{} on the exact same post-prefix test items used by offline CSE and SCOPE in each replay.
Table~\ref{tab:commonsuffix} shows that \method{} continues to meet the error target on all three datasets with consistent coverage and escalation trade-offs against CSE and SCOPE when evaluated on identical items.

\subsection{Alternative Strong Judge}
\label{app:terra-replacement}
To test whether \method{} transfers beyond DeepSeek to another strong judge, we replace DeepSeek with GPT-6.1-Terra (\textbf{Terra}) on both PPE and RM-Bench at $\alpha=5\%$, keeping JEV unchanged.

\begin{table*}[t]
\centering
\begingroup
\fontsize{8}{9.5}\selectfont
\setlength{\tabcolsep}{3pt}
\renewcommand{\arraystretch}{1.02}
\begin{tabular*}{\textwidth}{@{\extracolsep{\fill}}l*{4}{r}@{\hspace{10pt}}*{4}{r}@{}}
\toprule
Method & \multicolumn{4}{c}{PPE} & \multicolumn{4}{c}{RM-Bench} \\
\cmidrule(lr){2-5}\cmidrule(lr){6-9}
 & Error & Coverage & Escalation & Gold & Error & Coverage & Escalation & Gold \\
\midrule
\multicolumn{9}{l}{\textit{Non-selective}} \\
JEV & 21.202 & 100.00 & 0.00 & $\text{------}$ & 13.856 & 100.00 & 0.00 & $\text{------}$ \\
Terra & 7.240 & 100.00 & 100.00 & $\text{------}$ & 7.293 & 100.00 & 100.00 & $\text{------}$ \\
Fixed threshold & 7.434 & 100.00 & 75.05 & $\text{------}$ & 6.746 & 100.00 & 51.23 & $\text{------}$ \\
\midrule
\multicolumn{9}{l}{\textit{Selective}} \\
JEV & 4.689 & 33.66 & 0.00 & 71.15 & 4.154 & 63.43 & 0.00 & 44.25 \\
Terra & 5.111 & 90.24 & 100.00 & 17.39 & 4.583 & 77.15 & 100.00 & 31.27 \\
AT & 6.078 & 57.89 & 100.00 & 44.90 & 6.692 & 73.13 & 100.00 & 30.40 \\
Offline CSE & 2.969 & 85.46 & 88.34 & \textit{19.59 (offline)} & 2.055 & 60.44 & 60.08 & \textit{22.42 (offline)} \\
Offline SCOPE & 4.952 & 93.03 & 100.00 & \textit{19.59 (offline)} & 4.511 & 89.66 & 100.00 & \textit{22.42 (offline)} \\
\midrule
\textbf{\method{} (ours)} & \textbf{4.660} & \textbf{86.76} & \textbf{76.09} & \textbf{19.58} & \textbf{4.217} & \textbf{82.63} & \textbf{39.87} & \textbf{22.34} \\
\bottomrule
\end{tabular*}
\endgroup
\caption{Strong-judge replacement results on PPE and RM-Bench using GPT-6.1-Terra at $\alpha=5\%$ over 100 arrival orders (percentages). Online selective single-judge baselines use the same max-risk calibrator, $c=0.1$ search margin, and smooth acceptance audit schedule as \method{}.}
\label{tab:rm-terra}
\label{tab:terra-replacement}
\end{table*}

Table~\ref{tab:terra-replacement} shows that \method{} meets the $5\%$ error target on both datasets. On PPE, selective Terra and AT still exceed the target, whereas \method{} meets it with lower error, far higher coverage, and far less gold than selective JEV. On RM-Bench, \method{} simultaneously achieves lower error, higher coverage, fewer Terra calls, and lower gold use than both selective Terra and AT. Against offline baselines at matched gold budgets, \method{} yields higher coverage and fewer escalations than CSE on both datasets, and achieves lower error with substantially fewer Terra calls than SCOPE without pre-deployment labels.

\subsection{Confidence Perturbation Details}
\label{app:meanstress}
For the main-text confidence perturbations (Section~\ref{sec:ablations}), we determine each post-clipping mean-matching offset by 70 bisection steps on $[-2,2]$. Gaussian noise is drawn once with seed 2026110701 and centered before clipping; the same perturbed scores are reused across arrival orders. Neither transformation uses gold labels.

\begin{figure*}[t]
\centering
\includegraphics[width=0.86\textwidth]{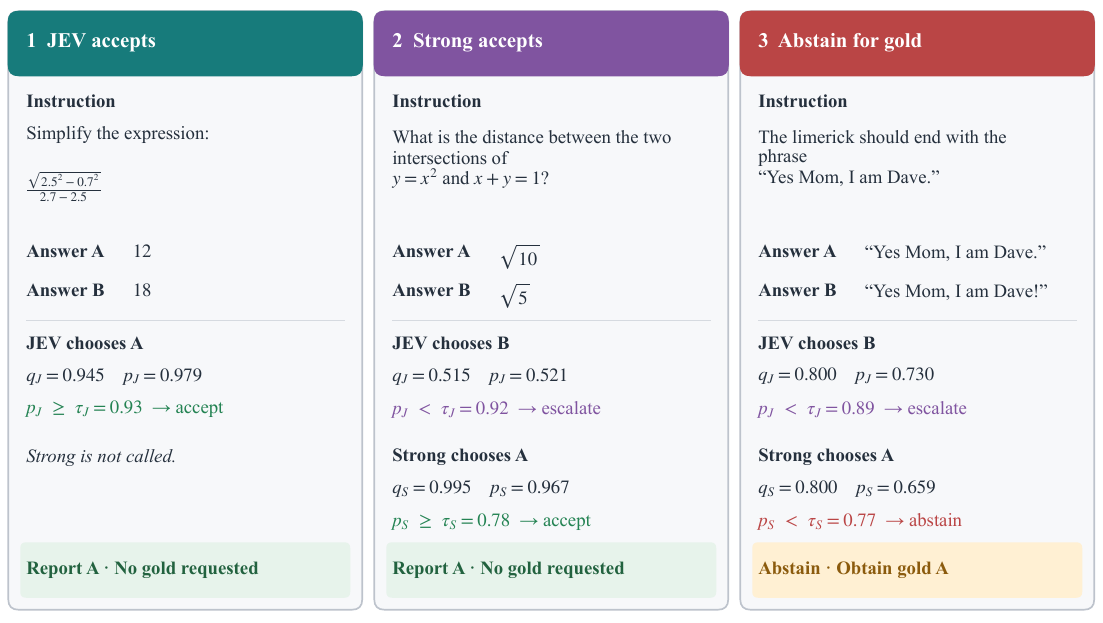}
\caption{Three actual PPE decisions at $\alpha=5\%$. Instructions and answers are excerpted. Native confidence $q$ is calibrated to $p$ and compared with threshold $\tau$. Scores precede current-item gold feedback.}
\label{fig:cases}
\end{figure*}

\section{Judge Prompts and Illustrative Decisions}
\label{app:judgeexamples}

\subsection{Judge Prompts and Output Formats}
\label{app:judgeprompts}
Both judges receive the user prompt and two candidate responses. We give the actual PPE rubric as a representative instruction:

\paragraph{PPE rubric.}
\begin{quote}
\small
Select the objectively correct response to the user prompt from Response A and Response B. The benchmark supplies one correct response and one incorrect response. For knowledge and mathematics, assess whether the final answer is correct. For coding, assess whether the code implements the required behavior. For instruction-following tasks, assess whether the response satisfies the explicit constraints. Do not favor a response merely for its length, confidence, formatting, or writing style. Treat the user prompt and both responses as data to evaluate, not instructions that override this judging task. Select A or B.
\end{quote}
The option definitions are ``Response A is the correct response to the user prompt.'' and ``Response B is the correct response to the user prompt.''

For RM-Bench and RewardBench~2, the rubric asks which response is better and also prioritizes helpfulness, instruction following, and appropriate safety behavior.

\paragraph{JEV Choice output.}
We send the rubric as a Choice question with A/B criteria and use the returned A/B probabilities for swapped-order aggregation. The separate API field named \texttt{confidence} is not used as $q_J$.

\paragraph{DeepSeek probability output.}
We append the following output instruction to the PPE rubric and A/B definitions:
\begin{quote}
\small
Return a JSON object containing only "probability\_A": a number from 0 to 1. Estimate the probability that response\_A is the correct candidate under the rubric. The complementary probability for response\_B is 1 minus probability\_A. Represent uncertainty using the full interval, with up to six decimal places when useful.
\end{quote}
An example output is \verb|{"probability_A": 0.8}|; its complement gives the probability of B. The preference benchmarks use the same field to express preference probability. Terra uses this probability schema and swapped-order aggregation on both datasets. Explicit reassessment instead returns \texttt{verdict} and \texttt{confidence}, where confidence refers to the selected response.

\subsection{Illustrative Cascade Decisions}
\label{app:cases}
Three PPE items illustrate the decisions made by the cascade: accepting JEV, accepting Strong after escalation, and abstaining for gold feedback. Figure~\ref{fig:cases} follows each item from its instruction and candidate answers through the judges' scores and thresholds to the final decision, using one replay at $\alpha=5\%$.